\documentclass[letterpaper]{article} %
\usepackage[preprint]{aaai2027} %
\usepackage[hyphens]{url} %
\usepackage{graphicx} %
\usepackage{natbib} %
\usepackage{caption} %
\usepackage{booktabs}
\usepackage{amsfonts}
\usepackage{amsmath,amssymb,amsthm,bm}
\usepackage{makecell}
\usepackage{xfrac}
\usepackage{multirow}

\newtheorem{theorem}{Theorem}[section]
\newtheorem{lemma}[theorem]{Lemma}

\newtheorem{proposition}[theorem]{Proposition}
\theoremstyle{definition}
\newtheorem{definition}[theorem]{Definition}

\theoremstyle{remark}
\newtheorem{remark}[theorem]{Remark}

\newcommand{\E}{\mathbb{E}}

\newcommand{\KL}{\mathrm{D}_{\mathrm{KL}}}

\newcommand{\simplex}{\Delta}
\newcommand{\defeq}{\triangleq}
\newcommand{\eps}{\varepsilon}
\newcommand{\ignore}[1]{}
\newcommand{\snote}[1]{}
\newcommand{\nnote}[1]{}

\title{Convex Information-Theoretic Formulation for Source-Free Multiple-Source Domain Adaptation}
\author{
    Noga Zemer\textsuperscript{\rm 1},
    Yishay Mansour\textsuperscript{\rm 2,3},
    Shai Fine\textsuperscript{\rm 4}
}
\affiliations{
    \textsuperscript{\rm 1}Reichman University, Israel\\
    \textsuperscript{\rm 2}Blavatnik School of Computer Science and AI, Tel Aviv University, Israel\\
    \textsuperscript{\rm 3}Google Research\\
    \textsuperscript{\rm 4}Data Science Institute, Reichman University, Herzliya, Israel\\
    noga.zohar@post.runi.ac.il, mansour.yishay@gmail.com, shai.fine@runi.ac.il
}

\begin{document}
\maketitle

\begin{abstract}
We introduce XI-FORM, a convex and globally solvable framework for source-free multiple-source domain adaptation. We study the classical mixture-adaptation setting in which the target distribution is an unknown convex mixture of source domains, while only fixed pretrained source experts and aggregate source-level information are available; source training data and target labels are not. Although distribution-weighted hypotheses possess strong theoretical guarantees, existing constructive methods rely on non-convex optimization and provide only stationary-point guarantees. We reinterpret the problem as a constrained channel-capacity problem and derive convex programs that jointly learn global source weights and instance-level expert responsibilities under source-risk constraints. The resulting solutions are globally optimal, keep all source experts fixed, and admit explicit optimality conditions and a posteriori risk certificates. Experiments on controlled source-mixture targets demonstrate consistent improvements over the closest non-convex distribution-weighted baseline and performance approaching an oracle with knowledge of the true target mixture.
\end{abstract}

\section{Introduction}
\label{sec:introduction}

Many machine learning applications involve multiple organizations or environments, each with its own data distribution and a locally trained predictor. These organizations may wish to collaborate on a predictor for a new deployment population while privacy, regulatory, security, or proprietary constraints prevent sharing raw training data. Instead, only pretrained models and limited aggregate statistics can be exchanged. Examples include hospitals sharing diagnostic models but not patient records, or financial institutions cooperating on fraud detection while keeping customer data private.

A common feature of these settings is that the target population is not entirely new. Rather, it often combines populations already represented by the participating organizations. For example, patients at a new hospital may come from the same region as those served by existing hospitals, and customers of a new financial platform may come from populations previously served by several institutions. The target domain can naturally be viewed as a mixture of the source domains with unknown proportions. This assumption provides a principled model of distribution shift when the deployment population is composed of previously observed populations.

Motivated by such scenarios, we study the multiple-source domain adaptation (MSDA) setting of \citet{mansour2008multipleSources} in a source-free regime, where source training data are unavailable during adaptation. Instead, adaptation uses fixed pretrained source experts, shareable source statistics, and unlabeled target observations. There are \(k\) source distributions \(P_1,\ldots,P_k\) over an input space \(\mathcal X\), where each \(t\in[k]\) indexes a source organization (e.g., a hospital and its patient population). Each source has a fixed hypothesis \(h_t\) whose expected loss on \(P_t\) is at most \(\varepsilon\), under a convex non-negative loss. A common characteristic of the motivating applications is that the deployment population is not entirely novel, but is composed of individuals drawn from populations already represented by the participating organizations. Consequently, the target distribution may naturally be viewed as an unknown mixture of the source distributions,
\[
P_\lambda
=
\sum_{t=1}^k \lambda_t P_t,
\qquad
\lambda\in\Delta_k.
\]
Examples include a new hospital serving patients from regions covered by several existing hospitals, or a financial platform whose users originate from customer bases spread across several institutions. The goal is to construct a predictor with small risk on \(P_\lambda\), uniformly over the unknown mixture weights. This mixture assumption defines the theoretical and empirical scope of our work.

A fixed convex combination of the source hypotheses is insufficient:
\citet{mansour2008multipleSources} showed that it may fail even when every
source hypothesis is perfect on its own domain. Their key insight was that the
combination weights should depend on the input point. This led to the notion of
a \emph{distribution-weighted hypothesis}. Let
\(p_{i\mid j}=P_j(x_i)\) denote the likelihood of \(x_i\) under source
\(j\). The corresponding expert weights and predictor are:
\[
q_{j\mid i}(z)
=
\frac{z_j p_{i\mid j}}
{\sum_{s=1}^k z_s p_{i\mid s}},
\qquad
h_z(x_i)
=
\sum_{j=1}^k q_{j\mid i}(z)h_j(x_i).
\]
Here, \(z\in\Delta_k\) defines the global source weights and
\(q_{j\mid i}(z)\) the induced sample-dependent expert weights. The vector
\(z\) is distinct from the unknown target-mixture vector \(\lambda\), although
for a known mixture, \citet{mansour2008multipleSources} showed that choosing
\(z=\lambda\) achieves risk at most \(\varepsilon\) on \(P_\lambda\). For
unknown \(\lambda\), they proved that, for every \(\delta>0\), there exist a
smoothing parameter and \(z\) such that the resulting hypothesis has risk at
most \(\varepsilon+\delta\) on every mixture \(P_\lambda\). However, this
fixed-point result is existential and does not provide an algorithm for finding
\(z\).

\citet{hoffman2018algorithmsTheoryMSA} extended this framework to stochastic
labeling and proposed a constructive difference-of-convex (DC) method for learning normalized
distribution-weighted hypotheses. However, the resulting problem is non-convex
and convergence is guaranteed only to a stationary point. Thus, a globally
optimal, implementable aggregation method remains unavailable in this setting.

We address this gap by casting MSDA as an information-theoretic optimization
problem. Following \citet{lindley1956measure}, we view a statistical experiment as a
communication channel: a latent parameter is transmitted, and the observed
sample is the output. Here, the latent parameter
is the source index \(J\), the distributions \(P_1,\ldots,P_k\) define the
channel law, and source weights form a prior over channel inputs. Given
\(x_i\), the posterior probability of source \(j\) is exactly the
responsibility \(q_{j\mid i}\) used to combine the experts.

We denote the global weights by \(w\in\Delta_k\), playing the same role as
\(z\) in the distribution-weighted hypothesis. The corresponding
mutual-information objective is
\[
I(J;X)
=
\sum_{i=1}^n\sum_{j=1}^k
w_jp_{i\mid j}\log\frac{q_{j\mid i}}{w_j},
\]
where \(w_jp_{i\mid j}\) is the joint mass of source \(j\) and sample \(x_i\),
and \(q_{j\mid i}/w_j\) is the posterior-to-prior ratio. Maximizing this
quantity favors informative instance-level source responsibilities rather than
a global averaging rule. The objective is also connected to Bayes risk under
KL loss and generalized Jensen--Shannon
divergence~\cite{haussler1997minimax,scholl1998shannon,elyaniv1997agnostic}.
Its unconstrained maximizer is the channel-capacity prior, whose posterior has
the same form as the distribution-weighting rule of
\citet{mansour2008multipleSources}.

This observation leads to XI-FORM, a convex information-theoretic formulation
that learns global source weights and instance-level expert responsibilities
under source-domain performance constraints. We first derive an ideal
loss-constrained channel-capacity program, analogous to a capacity--expense
problem~\cite{Blahut1974} (provided in the supplementary material), but it requires unavailable pointwise losses. We
therefore replace them with domain-level risks, preserving convexity and
obtaining an implementable source-free program with a global optimum.

Empirically, we evaluate XI-FORM on controlled source-mixture targets from
three multi-domain benchmarks. To isolate the aggregation problem, all methods
use the same frozen source experts and source-evidence estimates and differ
only in their combination rule. Thus, the experiments evaluate fixed-expert
aggregation under the mixture assumption rather than arbitrary domain shifts
or methods requiring source data or retraining. In this setting, XI-FORM
consistently outperforms the DC method of \citet{hoffman2018algorithmsTheoryMSA} and often approaches an oracle that uses the true
target-mixture weights.

Our contributions are summarized as follows:

\begin{itemize}
    \item We cast distribution-weighted source aggregation as a
    channel-capacity problem, with global source weights as a prior and
    \(q_{j\mid i}\) as posterior expert responsibilities.

    \item We introduce XI-FORM, a globally solvable convex formulation with optimality conditions, posterior risk certificates, and minimax and target-adaptive variants.

    \item On controlled source-mixture targets from three multi-domain
    benchmarks, XI-FORM consistently improves over the closest non-convex
    distribution-weighted baseline and often approaches the oracle reference.
\end{itemize}

\section{Related Work}
\label{sec:related-work}

Our work connects source-free adaptation with the theoretical literature on
multiple-source mixture targets.

\noindent\textbf{Unsupervised domain adaptation.}
Unsupervised domain adaptation typically assumes labeled source data and an
unlabeled target domain. Major approaches include discrepancy-based theory
\cite{benDavid2010differentDomains,zhang2019generalUpperBoundUDA}, adversarial
alignment \cite{ganin2016dann,hoffman2018cycada,saito2018mcd}, and moment
matching \cite{sun2016deepcoral}. These methods provide the broader adaptation
context, but do not study the fixed-expert, source-free mixture-target problem
considered here.

\noindent\textbf{MSDA with source-data access.}
Multi-source domain adaptation extends this setting to several labeled source
domains available during adaptation. Representative approaches include
adversarial alignment \cite{zhao2018mdan}, moment matching
\cite{peng2019m3sda}, information-theoretic regularization
\cite{park2021mian}, expert combination and source selection
\cite{guo2018moe,yang2020cmss,nguyen2021stem}, and optimal transport
\cite{montesuma2021wbt,turrisi2020wjdot}. Some methods also estimate mixture
weights or exploit convex-mixture structure
\cite{turrisi2020wjdot,deng2023mixtureWeightEstimation}. These approaches
generally retain access to source samples and often adapt model parameters
through non-convex objectives, whereas we keep all source experts fixed.

\noindent\textbf{Source-free adaptation.}
Source-free domain adaptation removes access to the original source samples and
instead adapts from pretrained source models. Our access model additionally
allows aggregate source-level quantities, such as validation risks, but
does not assume access to pointwise source losses. This source-free restriction
specifies which information is available; it does not by itself provide a formal
privacy guarantee. In the single-source case, \citet{liang2020shot} introduced SHOT for source-hypothesis transfer. Multi-source-free methods combine
multiple pretrained models using pseudo-labels, source-importance estimates,
uncertainty, evidential weighting, ensembles, generative models, or model-zoo
mechanisms
\cite{ahmed2021decision,DEMS,dong2021caida,han2023date,FREEDOM,
song2024uad,pei2024evidential,li2024agile,pei2024zooMsfda}.
Unlike these approaches, we study an explicit source-mixture model and derive a
convex distribution-weighted formulation with risk guarantees.

\noindent\textbf{Theory for mixture targets.}
The theoretical line most closely related to our work models the target as a
convex mixture of source distributions and studies distribution-weighted
hypotheses
\cite{mansour2008multipleSources,mansour2012renyi}. \citet{hoffman2018algorithmsTheoryMSA}
extended this framework to stochastic labeling, normalized predictors, and
cross-entropy loss, and proposed the closest constructive predecessor to our
method: a difference-of-convex algorithm for learning distribution-weighted
hypotheses
\cite{zhang2021msaTheoryAlgorithms}.
Related work studies source-density estimation, limited target labels, and
additional generalization guarantees
\cite{zalman2023renyi_msa,mansour2021limitedTargetLabels,
pentina2019msdaGuarantees,chen2023algorithmDependent}.
We retain the explicit mixture-target model and the distribution-weighted routing principle, but introduce a different source-data-free convex construction whose global optimum can be computed efficiently.

\section{Preliminaries and Problem Setting}
\label{sec:preliminaries}

We consider \(k\) source domains indexed by \(t\in[k]\). Source \(t\) is
described by a joint distribution \(P_t\) over
\(\mathcal{X}\times\mathcal{Y}\) and provides a fixed predictor
\(h_t:\mathcal{X}\to\mathcal{Y}\). Let
\(\ell:\mathcal{Y}\times\mathcal{Y}\to\mathbb{R}_+\) be a bounded convex loss.
For any distribution \(P\) and predictor \(h\), define the expected risk
\[
\mathcal{L}(P,h)
\defeq
\mathbb{E}_{(x,y)\sim P}\!\left[\ell(h(x),y)\right].
\]
We assume that each expert performs well on its own domain:
\begin{equation}
\label{ass:quality}
\mathcal{L}(P_t,h_t)\le \eps,
\qquad
\forall t\in[k].
\end{equation}

The unlabeled target distribution is assumed to belong to the convex hull of the
source distributions:
\begin{equation}
\label{eq:target-mixture}
P_\lambda
\defeq
\sum_{t=1}^k \lambda_t P_t,
\qquad
\lambda\in\simplex_k.
\end{equation}

For an empirical support
\(\{x_i\}_{i=1}^n\subset\mathcal{X}\), let
\(p_{i\mid t}\ge 0\) denote the normalized source-evidence mass assigned by
source \(t\) to \(x_i\), with
\[
\sum_{i=1}^n p_{i\mid t}=1
\qquad
\forall t\in[k].
\]
When labels are available for analysis, define the loss of expert \(j\) on
sample \(i\) by \(\ell_{i\mid j}\), and the corresponding source-\(t\) risk of expert \(j\) by \(L_t^j\)
\[
\ell_{i\mid j}
\defeq
\ell(h_j(x_i),y_i),
\qquad
L_t^j
\defeq
\sum_{i=1}^n p_{i\mid t}\ell_{i\mid j}.
\]

The final predictor combines the frozen
experts:
\begin{equation}
\label{eq:post-hypothesis}
h(x_i)
=
\sum_{j=1}^k q_{j\mid i}h_j(x_i).
\end{equation}

\section{An Information-Theoretic Formulation for MSDA}
\label{sec:per-domain-kl}

We now turn the channel interpretation into a convex optimization problem.
The variables \(w\) and \(Q\) determine global source weights and
instance-level expert responsibilities. To ensure that these responsibilities yield reliable predictions, we introduce, for each source \(t\), a
domain-level expert distribution \(r_{\cdot\mid t}\in\simplex_k\). It must satisfy
the source-risk constraint
\begin{equation}
\label{eq:risk-constraint}
\sum_{j=1}^k r_{j\mid t}L_t^j\le \eps,
\qquad
\forall t\in[k].
\end{equation}
Thus, \(r_{\cdot\mid t}\) represents a feasible combination of experts whose
average risk on source domain \(t\) is at most \(\eps\).

\begin{definition}[Per-domain alignment]
For each source domain \(t\in[k]\), define
\begin{equation}
\label{eq:kappa-t}
\kappa_t(Q,R)
\defeq
\sum_{i=1}^n p_{i\mid t}
\KL\!\left(r_{\cdot\mid t}\,\middle\|\,q_{\cdot\mid i}\right).
\end{equation}
\end{definition}

The quantity \(\kappa_t(Q,R)\) measures how closely the instance-level routing
\(q_{\cdot\mid i}\) agrees, on average over source \(t\), with a domain-level
expert distribution that satisfies the risk constraint. Small
\(\kappa_t(Q,R)\) means that the sample-dependent router (Q) remains close, on source domain (t), to a domain-level expert mixture whose aggregate risk is at most \(\eps\). 

Our objective has three components. The first is the mutual-information
term induced by the channel model. The second penalizes disagreement between
instance-level routing and risk-feasible domain-level expert distributions. The
third is a diagonal tie-breaker favoring source \(t\)'s own expert when it
performs strictly better than the allowed risk level.

\begin{definition}[XI-FORM]
\begin{equation}
\label{eq:P2}
\tag{XI-FORM}
\begin{aligned}
\max_{w,Q,R}\quad
& \sum_{i=1}^n\sum_{j=1}^k
w_j p_{i\mid j}\log\frac{q_{j\mid i}}{w_j}
\\
& {}-\eta\sum_{t=1}^k \kappa_t(Q,R)
+\beta\sum_{t=1}^k r_{t\mid t}(\eps-L_t^t)
\\
\text{s.t.}\quad
& \sum_{j=1}^k r_{j\mid t}L_t^j\le \eps
\qquad \forall t\in[k],
\\
& q_{\cdot\mid i}\in\simplex_k
\qquad \forall i\in[n],
\\
& r_{\cdot\mid t}\in\simplex_k
\qquad \forall t\in[k],
\qquad
w\in\simplex_k.
\end{aligned}
\end{equation}
\end{definition}

Here, \(\eta\ge0\) controls alignment strength and \(\beta\ge0\) controls the
diagonal tie-breaker.

\begin{proposition}[Convexity]
\label{prop:P2-convex}
Problem~\eqref{eq:P2} is a convex optimization problem, i.e., a maximization of
a concave objective over a convex feasible set. Consequently, every local
optimum is globally optimal.
\end{proposition}

\begin{proposition}[Distribution-weighted feasible anchor]
\label{prop:P2-lambda-feasible}
Suppose \(L_t^t\le \eps\) for all \(t\in[k]\). For any
\(\lambda\in\simplex_k\) and \(\tau>0\), define
\[
q^{(\lambda,\tau)}_{j\mid i}
\defeq
\frac{\lambda_jp_{i\mid j}+\tau}
{\sum_{s=1}^k\lambda_sp_{i\mid s}+k\tau}.
\]
Then setting \(w=\lambda\) and
\(r_{\cdot\mid t}=\delta_t\) yields a feasible point of
Problem~\eqref{eq:P2}. If \(\lambda_t>0\) for all \(t\), the same construction
is feasible at \(\tau=0\).
\end{proposition}

Thus, the classical distribution-weighted posterior is contained in the
feasible set of XI-FORM.

\paragraph{KKT characterization}
The optimality conditions form a coupled system. Let

\[
A_{jt}(Q)\defeq \sum_{i=1}^n p_{i\mid t}\log q_{j\mid i}.
\]
Then the optimal domain-level expert distribution satisfies
\begin{equation}
\label{eq:P2-r}
r^*_{j\mid t}
\propto
\exp\!\Big\{A_{jt}(Q^*)-\frac{\theta_t}{\eta}L_t^j
+\frac{\beta}{\eta}\mathbf{1}\{j=t\}(\eps-L_t^t)\Big\},
\end{equation}
for some dual multipliers \(\theta_t\ge 0\). Thus,
\(r^*_{\cdot\mid t}\) places more mass on experts that agree with the routing
on domain \(t\), while penalizing experts with larger risk \(L_t^j\). The instance-level responsibilities satisfy
\begin{equation}
\label{eq:P2-q}
q^*_{j\mid i}
=
\frac{
w^*_j p_{i\mid j}
+\eta\sum_{t=1}^k p_{i\mid t}r^*_{j\mid t}
}{
\sum_{s=1}^k w^*_s p_{i\mid s}
+\eta\sum_{t=1}^k p_{i\mid t}
}.
\end{equation}
The first term in the numerator is the classical distribution-weighted
contribution, as the second pulls the local routing toward the
risk-feasible domain-level expert distributions.

The optimal global source weights satisfy
\begin{equation}
\label{eq:P2-w}
w^*_j
=
\frac{
\exp\!\big(\sum_{i=1}^n p_{i\mid j}\log q^*_{j\mid i}\big)
}{
\sum_{s=1}^k
\exp\!\big(\sum_{i=1}^n p_{i\mid s}\log q^*_{s\mid i}\big)
}.
\end{equation}
Together, these equations form a coupled KKT system. The parameter \(\eta\)
interpolates between the classical distribution-weighted posterior and stronger
alignment with the risk-feasible domain-level expert distributions.

\begin{proposition}[Recovery of the distribution-weighted posterior]
\label{prop:P2-eta-zero}
Let \(\{(w^{(\eta)},Q^{(\eta)},R^{(\eta)})\}_{\eta>0}\) be optimal solutions of
\eqref{eq:P2}, and suppose \(w^{(\eta)}\to \bar w\). Then, for every \(i\) such
that \(\sum_s \bar w_s p_{i\mid s}>0\),
\[
q^{(\eta)}_{j\mid i}\to
\frac{\bar w_j p_{i\mid j}}
{\sum_{s=1}^k \bar w_s p_{i\mid s}}.
\]
\end{proposition}

As $\eta \to 0$, XI-FORM recovers the classical distribution-weighted posterior with weights $\bar w$.

\paragraph{A posteriori certificate.}
The learned alignment values \(\kappa_t^*\) yield the following risk bound.

\begin{theorem}[Performance bound]
\label{thm:P2-cert}
Let \((w^*,Q^*,R^*)\) be any feasible solution of~\eqref{eq:P2}, let
\(h^*\) be the predictor induced by \(Q^*\), and define
\(\kappa_t^*\defeq\kappa_t(Q^*,R^*)\). For each source domain \(t\), let
\[
\rho(x_i)
\defeq
\max_{j\in[k]}\ell_{i\mid j}
-
\min_{j\in[k]}\ell_{i\mid j},
\qquad
V_t
\defeq
\sqrt{\E_{x\sim P_t}\!\left[\rho(x)^2\right]}.
\]
Then, for every \(t\in[k]\),
\begin{equation}
\label{eq:P2-bound}
\mathcal{L}(P_t,h^*)
\le
\eps+\frac{1}{\sqrt{2}}V_t\sqrt{\kappa_t^*}.
\end{equation}
Consequently, for every mixture
\(P_\lambda=\sum_{t=1}^k\lambda_tP_t\),
\begin{equation}
\label{eq:P2-mixture-bound}
\mathcal{L}(P_\lambda,h^*)
\le
\eps+
\sum_{t=1}^k
\lambda_t
\frac{1}{\sqrt{2}}V_t\sqrt{\kappa_t^*}.
\end{equation}
\end{theorem}

\paragraph{Interpretation.}
The residual separates two factors. The alignment term
\(\kappa_t^*\) measures the distance between instance-level routing and a
risk-feasible domain-level expert distribution on source \(t\), while \(V_t\)
measures expert-loss spread. Thus, misalignment matters little when experts
behave similarly, and the residual vanishes for \(V_t=0\).

Because \(V_t\) uses the full range of expert losses, the certificate may be
conservative when a single poorly matched expert is an outlier. This affects the
tightness of the bound, not the learned predictor convexity. Additional analysis of identical, disjoint, and
approximately disjoint source domains is provided in the supplementary
material.

\section{XI-FORM Variants: Worst-Case and Target-Adaptive Alignment}
\label{sec:P2-variants}

The base formulation penalizes the sum of the per-domain alignment terms and is
agnostic to the target mixture. We next introduce two variants that use
different assumptions about the target: XI-FORM-A provides worst-case control
when the mixture is completely unknown, while XI-FORM-B uses an estimate derived
from unlabeled target observations.

\paragraph{Worst-case alignment: XI-FORM-A.}
When no information about the target mixture is available, it is natural to
control the worst-aligned source domain rather than the sum of alignments.
Accordingly, XI-FORM-A replaces
\(\sum_t\kappa_t(Q,R)\) with
\(\max_{t\in[k]}\kappa_t(Q,R)\). Introducing an epigraph variable \(s\)
gives the equivalent convex program
\begin{equation}
\label{eq:P2A}
\tag{XI-FORM-A}
\begin{aligned}
\max_{w,Q,R,s}\quad
& \sum_{i,j} w_jp_{i\mid j}\log\frac{q_{j\mid i}}{w_j}
-\eta s
+\beta\sum_t r_{t\mid t}(\eps-L_t^t)
\\
\text{s.t.}\quad
& \kappa_t(Q,R)\le s
\qquad \forall t\in[k],
\\
& \text{and the constraints of~\eqref{eq:P2}.}
\end{aligned}
\end{equation}

For fixed \(w,Q,R\), the objective decreases with \(s\). Therefore, at any
optimum,
\[
s^*=\max_{t\in[k]}\kappa_t(Q,R),
\]
so the epigraph form is exactly equivalent to directly penalizing the maximum
alignment term. Its KKT system has domain-specific multipliers
\(\mu_t\ge 0\) satisfying \(\sum_t\mu_t=\eta\). By complementary slackness,
\(\mu_t\) can be positive only for domains attaining the worst alignment,
\(\kappa_t(Q,R)=s^*\).

Because the risk of a mixture is linear in its mixture weights,
\[
\sup_{\lambda\in\simplex_k}
\mathcal{L}(P_\lambda,h^*)
=
\max_{t\in[k]}\mathcal{L}(P_t,h^*).
\]
Hence XI-FORM-A admits the uniform certificate
\begin{equation}
\label{eq:P2A-bound}
\sup_{\lambda\in\simplex_k}
\mathcal{L}(P_\lambda,h^*)
\le
\eps+
\max_{t\in[k]}
\frac{1}{\sqrt{2}}V_t\sqrt{\kappa_t^*}.
\end{equation}

\paragraph{Target-adaptive alignment: XI-FORM-B.}
When unlabeled target observations are available, their source-evidence scores
can be used to estimate which source domains are most represented in the
target. Define
\[
\tilde p_{t\mid i}
\defeq
\frac{p_{i\mid t}}
{\sum_{s=1}^k p_{i\mid s}},
\qquad
\tilde p_t
\defeq
\frac{1}{n}\sum_{i=1}^n \tilde p_{t\mid i}.
\]
Here, \(\tilde p_{t\mid i}\) is the normalized source-\(t\) evidence for sample
\(x_i\), and \(\tilde p_t\) is its average over the unlabeled target sample.
XI-FORM-B weights each domain-alignment term by this estimated target
composition:
\begin{equation}
\label{eq:P2B}
\tag{XI-FORM-B}
\begin{aligned}
\max_{w,Q,R}\quad
& \sum_{i,j} w_jp_{i\mid j}
  \log\frac{q_{j\mid i}}{w_j}
\\
& {}-\eta\sum_{t=1}^k
  \tilde p_t\,\kappa_t(Q,R)
+\beta\sum_t r_{t\mid t}(\eps-L_t^t)
\\
\text{s.t.}\quad
& \text{the constraints of~\eqref{eq:P2}.}
\end{aligned}
\end{equation}Its KKT system has the same form as that of XI-FORM, with the domain-\(t\)
alignment strength scaled from \(\eta\) to \(\eta\tilde p_t\). Let
\[
a_t^*
\defeq
\frac{1}{\sqrt{2}}V_t\sqrt{\kappa_t^*}.
\]
Then, for any true target mixture \(\lambda\in\simplex_k\),
\begin{equation}
\label{eq:P2B-bound}
\mathcal{L}(P_\lambda,h^*)
\le
\eps
+\sum_{t=1}^k \tilde p_t a_t^*
+\frac{\max_t a_t^*-\min_t a_t^*}{2}
\|\lambda-\tilde p\|_1.
\end{equation}
The final term quantifies the cost of estimating the target composition
incorrectly. When \(\tilde p=\lambda\), it vanishes and the certificate reduces
to the mixture-weighted bound in~\eqref{eq:P2-mixture-bound}.

\paragraph{Variant selection.}
The base XI-FORM formulation is a distribution-agnostic default.
XI-FORM-A is appropriate when the target mixture is unknown and uniform
worst-case protection is desired. XI-FORM-B is preferable when the
source-evidence scores provide a credible estimate of the target composition.
All three formulations remain convex and share the same per-domain certificate;
they differ only in how the domain-alignment terms are aggregated.

\section{Experiments}
\label{sec:experiments}
\begin{table*}[t]
\centering
\small
\setlength{\tabcolsep}{1mm}

\begin{tabular}{lcccccc}
\midrule
\multirow{2}{*}{\textbf{Method}}
& \multicolumn{6}{c}{\textbf{Test Datasets}} \\
\cmidrule(lr){2-7}
& \textbf{A+C} & \textbf{A+P} & \textbf{A+R}
& \textbf{C+P} & \textbf{C+R} & \textbf{P+R} \\
\midrule
SRC-A
& $65.50{\pm}0.1$ & $75.00{\pm}0.5$ & $80.20{\pm}3.1$
& $46.40{\pm}0.9$ & $52.30{\pm}1.3$ & $60.10{\pm}0.6$ \\
SRC-C
& $70.50{\pm}0.7$ & $50.70{\pm}0.6$ & $51.70{\pm}1.9$
& $75.70{\pm}0.6$ & $77.80{\pm}0.3$ & $58.30{\pm}0.6$ \\
SRC-P
& $40.00{\pm}1.1$ & $70.40{\pm}0.2$ & $51.60{\pm}2.6$
& $68.10{\pm}0.6$ & $52.20{\pm}0.9$ & $82.30{\pm}0.5$ \\
SRC-R
& $50.40{\pm}1.7$ & $67.50{\pm}1.3$ & $76.20{\pm}3.9$
& $58.10{\pm}1.3$ & $69.60{\pm}1.1$ & $85.30{\pm}0.8$ \\
\midrule
Any-Expert
& $96.42{\pm}0.7$ & $97.74{\pm}0.6$ & $97.41{\pm}0.7$
& $97.83{\pm}0.2$ & $97.88{\pm}0.4$ & $98.66{\pm}0.1$ \\
ORACLE
& $93.64{\pm}1.2$ & $94.62{\pm}0.9$ & $93.76{\pm}0.8$
& $95.74{\pm}0.3$ & $95.23{\pm}0.2$ & $96.03{\pm}0.4$ \\
\midrule
UNIFORM
& $93.64{\pm}1.2$ & $94.62{\pm}0.9$ & $93.76{\pm}0.8$
& $95.74{\pm}0.3$ & $95.23{\pm}0.2$ & $96.03{\pm}0.4$ \\
DC
& $90.92{\pm}2.0$ & $88.80{\pm}3.1$ & $84.73{\pm}1.0$
& $91.10{\pm}2.5$ & $91.52{\pm}0.8$ & $90.39{\pm}1.6$ \\
\midrule
\ref{eq:P2}
& $93.80{\pm}1.2$ & $94.77{\pm}0.8$ & $93.82{\pm}0.8$
& $\mathbf{96.11{\pm}0.3}$ & $95.55{\pm}0.2$
& $\mathbf{96.66{\pm}0.2}$ \\
\ref{eq:P2A}
& $\mathbf{94.20{\pm}1.2}$ & $95.08{\pm}0.6$
& $\mathbf{94.13{\pm}0.8}$ & $96.08{\pm}0.3$
& $\mathbf{95.61{\pm}0.2}$ & $96.63{\pm}0.2$ \\
\ref{eq:P2B}
& $93.79{\pm}1.1$ & $\mathbf{95.10{\pm}1.1}$ & $93.72{\pm}1.3$
& $95.67{\pm}0.4$ & $94.29{\pm}0.2$ & $95.07{\pm}0.6$ \\
\midrule
\multirow{2}{*}{\textbf{Method}}
& \multicolumn{5}{c}{\textbf{Test Datasets}}
& \multirow{2}{*}{\textbf{Mean}} \\
\cmidrule(lr){2-6}
& \textbf{A+C+P} & \textbf{A+C+R}
& \textbf{A+P+R} & \textbf{C+P+R}
& \textbf{A+C+P+R} & \\
\midrule
SRC-A
& $65.40{\pm}0.1$ & $66.50{\pm}1.1$ & $70.80{\pm}0.2$
& $70.50{\pm}0.3$ & $62.90{\pm}0.1$ & $66.82$ \\
SRC-C
& $65.50{\pm}0.2$ & $67.10{\pm}0.2$ & $54.10{\pm}0.4$
& $68.90{\pm}1.2$ & $64.40{\pm}0.5$ & $69.11$ \\
SRC-P
& $59.80{\pm}0.5$ & $48.50{\pm}1.1$ & $69.70{\pm}0.7$
& $70.10{\pm}1.8$ & $61.30{\pm}1.1$ & $66.45$ \\
SRC-R
& $59.30{\pm}1.2$ & $66.20{\pm}0.2$ & $75.00{\pm}2.0$
& $71.60{\pm}0.5$ & $68.40{\pm}0.8$ & $69.55$ \\
\midrule
Any-Expert
& $97.45{\pm}0.4$ & $97.28{\pm}0.5$ & $97.62{\pm}0.6$
& $98.11{\pm}0.1$ & $97.74{\pm}0.4$ & $97.63$ \\
ORACLE
& $93.99{\pm}0.7$ & $93.41{\pm}0.7$ & $94.40{\pm}0.2$
& $94.80{\pm}0.3$ & $94.39{\pm}0.5$ & $95.14$ \\
\midrule
UNIFORM
& $93.99{\pm}0.7$ & $93.41{\pm}0.7$ & $94.40{\pm}0.2$
& $94.80{\pm}0.3$ & $\mathbf{94.39{\pm}0.5}$ & $94.13$ \\
DC
& $91.31{\pm}0.4$ & $89.84{\pm}1.0$ & $90.50{\pm}1.4$
& $90.70{\pm}0.3$ & $92.04{\pm}1.0$ & $90.81$ \\
\midrule
\ref{eq:P2}
& $94.23{\pm}0.7$ & $94.39{\pm}0.6$ & $94.52{\pm}0.1$
& $94.94{\pm}0.5$ & $93.31{\pm}0.3$ & $94.84$ \\
\ref{eq:P2A}
& $94.47{\pm}0.7$ & $\mathbf{94.41{\pm}0.7}$
& $\mathbf{94.53{\pm}0.2}$ & $\mathbf{95.14{\pm}0.5}$
& $94.01{\pm}0.5$ & $\mathbf{95.13}$ \\
\ref{eq:P2B}
& $\mathbf{94.68{\pm}1.0}$ & $93.85{\pm}0.8$
& $94.29{\pm}0.6$ & $94.20{\pm}0.4$
& $93.71{\pm}0.6$ & $94.38$ \\
\bottomrule
\end{tabular}

\caption{Office-Home classification accuracy with \(0\)-\(1\)-loss constraints
under uniform target mixtures in the all-source setting. All source experts are candidates. Oracle equals Uniform on all
mixtures shown.}
\label{tab:officehome_uniform}
\end{table*}

We evaluate the proposed convex source-free aggregation framework on three
standard multi-domain visual benchmarks: \textbf{Office-31}~\cite{saenko2010adapting},
\textbf{Office-Home}~\cite{officehome}, and \textbf{DomainNet}~\cite{peng2019m3sda}.
Our empirical objective is to test whether the proposed methods can recover effective fixed-expert aggregations when the target distribution is an unknown mixture of source domains. The evaluation is therefore not intended as a comparison of full target-adaptation pipelines, but as a controlled study of the aggregation problem defined by our theory. While many MSDA methods update feature extractors, classifier heads, or pseudo-labeling procedures during adaptation, our framework keeps all source encoders and classifiers frozen and uses only their fixed predictions together with source-evidence scores. Accordingly, all compared methods receive the same inputs and differ only in how they weight and combine the source experts.

\begin{table*}[t]
\centering
\small
\setlength{\tabcolsep}{1mm}

\begin{tabular}{lccccc}
\toprule
\multirow{2}{*}{\textbf{Method}}
& \multicolumn{4}{c}{\textbf{Target Domains}}
& \multirow{2}{*}{\textbf{Mean}} \\
\cmidrule(lr){2-5}
& \textbf{A+W} & \textbf{A+D} & \textbf{W+D} & \textbf{A+W+D} & \\
\midrule
\textbf{Target Weights}
& $(0.75,0,0.25)$
& $(0.2,0.8,0)$
& $(0,0.3,0.7)$
& $(0.15,0.65,0.2)$
& -- \\
\midrule
SRC-A
& $79.09{\pm}0.83$
& $67.43{\pm}1.14$
& $61.17{\pm}2.01$
& $69.39{\pm}1.25$
& $69.27$ \\
SRC-D
& $63.61{\pm}2.37$
& $92.06{\pm}2.38$
& $92.84{\pm}1.66$
& $93.26{\pm}1.63$
& $85.44$ \\
SRC-W
& $62.28{\pm}2.18$
& $84.34{\pm}1.55$
& $93.84{\pm}1.02$
& $87.72{\pm}1.92$
& $82.05$ \\

\midrule
Any-Expert
& $91.47{\pm}0.34$
& $98.80{\pm}0.65$
& $98.76{\pm}0.41$
& $98.88{\pm}0.34$
& $96.98$ \\
ORACLE
& $87.28{\pm}0.67$
& $94.28{\pm}0.97$
& $94.34{\pm}0.93$
& $95.44{\pm}1.01$
& $92.84$ \\
\midrule
UNIFORM
& $87.46{\pm}0.72$
& $94.40{\pm}0.77$
& $94.37{\pm}0.57$
& $95.30{\pm}0.88$
& $92.88$ \\
DC
& $87.44{\pm}0.69$
& $94.27{\pm}1.41$
& $94.60{\pm}1.04$
& $95.15{\pm}1.77$
& $92.87$ \\
\midrule
\ref{eq:P2}
& $88.02{\pm}0.68$
& $\mathbf{96.51{\pm}0.71}$
& $95.58{\pm}1.66$
& $95.30{\pm}0.95$
& $93.85$ \\
\ref{eq:P2A}
& $\mathbf{88.05{\pm}0.62}$
& $96.34{\pm}0.74$
& $95.51{\pm}1.66$
& $\mathbf{95.58{\pm}1.03}$
& $93.87$ \\
\ref{eq:P2B}
& $87.80{\pm}0.74$
& $96.34{\pm}0.47$
& $\mathbf{96.55{\pm}0.88}$
& $95.49{\pm}0.94$
& $\mathbf{94.05}$ \\
\bottomrule
\end{tabular}

\caption{Office-31 accuracy for non-uniform all-source mixtures. Weights follow
\((A,D,W)\): Amazon, DSLR, Webcam.}
\label{tab:office31_config_original_all_5seeds}
\end{table*}

\subsection{Experimental Setup}
\label{subsec:experimental_setup}

Across all datasets, the experimental pipeline has four stages. First, we train
one expert per source domain and keep it frozen during adaptation.
For all benchmarks, each source expert is a ResNet-50 initialized from ImageNet
and fine-tuned on its corresponding domain. Images are resized to
\(224\times224\) and normalized. Following \citet{saenko2010adapting}, Office-31 uses 20 labeled samples per
class for Amazon and 7 for DSLR and Webcam, with the rest held out for
evaluation. For Office-Home, each domain is split into an 80\% training subset
and a 20\% held-out evaluation subset. For Office-31 and Office-Home, we repeat
the full pipeline over five seeds, covering data splits, source-expert training,
and target-mixture sampling where applicable. DomainNet~\cite{peng2019m3sda}
uses the train/test splits and is therefore not resampled.

Second, before adaptation, we construct a fixed source-evidence model. We
extract ImageNet-ResNet50 features before the classification head, standardize
and project them to 64 PCA dimensions fitted on a balanced source sample.
In this shared latent space, we fit one GMM per source domain, select the number
of components by BIC over \(\{2,5,10,20,50\}\), and score each unlabeled target
sample under every source GMM. The resulting likelihood scores are
temperature-smoothed with \(T=5\) and column-normalized to form
\(P=(p_{i\mid t})\in\mathbb{R}^{n\times k}\), with
\(\sum_i p_{i\mid t}=1\). Each column defines a source-evidence distribution over the target. The same fixed matrix
\(P\) is supplied to every aggregation method, so density-estimation error is
shared across methods rather than confounded with the optimization procedure.

Third, we construct controlled target mixtures by sampling held-out examples
from source-domain blocks according to predefined mixture weights. When the
held-out domain sizes differ, we use the largest feasible subsample satisfying
the prescribed proportions, and therefore may subsample larger domains. This
produces target distributions with known mixture coefficients. These
coefficients are used only by the Oracle reference and are never provided to
XI-FORM or the other non-oracle methods. This protocol is intended to evaluate
the source-mixture problem assumed by the theory, rather than conventional
leave-one-domain-out adaptation.

Fourth, for each target mixture, the aggregation methods receive only frozen
expert predictions \(\Psi\in\mathbb{R}^{n\times k\times C}\) and a fixed
source-evidence matrix \(P\in\mathbb{R}^{n\times k}\), both evaluated on
unlabeled target samples. Here, \(\Psi_{ijc}\) is expert \(j\)'s class-\(c\)
probability for \(x_i\), and \(P_{it}\) is normalized source-\(t\) evidence for
\(x_i\). Target labels are used only for evaluation.

All comparison methods use the same fixed experts and source-evidence matrix \(P\).
\emph{SRC} reports the individual frozen source experts. Both \emph{Uniform}
and \emph{Oracle} use the classical distribution-weighted prediction rule
\[
q_{j\mid i}(w)
=
\frac{w_j p_{i\mid j}}
{\sum_{s=1}^k w_s p_{i\mid s}},
\qquad
\Psi^{(w)}_{ic}
=
\sum_{j=1}^k q_{j\mid i}(w)\Psi_{ijc}.
\]
Uniform sets \(w_j=1/k\), whereas Oracle sets \(w=\lambda\), using the true
target-mixture coefficients known only from the controlled target construction.
Consequently, Oracle coincides with Uniform for uniform target mixtures and
with SRC-\(j\) when \(\lambda_j=1\). Oracle is therefore a diagnostic reference
and is omitted when it coincides with either baseline.

\emph{DC} is the closest prior constructive method for distribution-weighted
aggregation
\cite{hoffman2018algorithmsTheoryMSA,zhang2021msaTheoryAlgorithms},
implemented following \citet{zalman2023renyi_msa}. We report its
mean and standard deviation over five random initializations. By contrast, for fixed \(\Psi\),
\(P\), solver backend, and hyperparameters, the convex programs are
deterministic. Their reported variability arises from data splits,
source-expert training, and target-mixture sampling.

The solver constraints use precomputed source-weighted expected losses, whereas evaluation uses unweighted target metrics. The framework is loss-agnostic; the main text reports accuracy using \(0\)-\(1\)-based constraints. For \(0\)-\(1\) loss, \emph{Any-Expert Accuracy} is the fraction of target
samples correctly predicted by at least one expert.
This label-dependent diagnostic measures the available experts' coverage of the target, but it is not an implementable adaptation method. The gap
between Oracle and Any-Expert Accuracy indicates how much additional accuracy
could be available from perfect sample-wise expert selection beyond routing
based on the true target-mixture weights and estimated source evidence.

Unless stated otherwise, experiments use all source experts. Results on
restricted source pools, cross-entropy constraints, density estimation,
hyperparameter selection, and computational cost are in the supplementary
material.

\subsection{Main Results}
\label{subsec:main_results}

\begin{table}[t]
\centering
\small
\setlength{\tabcolsep}{1mm}

\begin{tabular}{lllccc}
\toprule
\textbf{Strategy}
& \textbf{Solver}
& \textbf{Baseline}
& \textit{Win}
& \textit{Avg}
& \textit{Std} \\
\midrule

\multirow{9}{*}{Non-unif.}
& \multirow{3}{*}{XI-FORM}
& DC      & 57/57 & $+5.08$ & $4.24$ \\
&
& Uniform & 55/57 & $+5.00$ & $2.74$ \\
&
& Oracle  & 47/57 & $+1.40$ & $1.81$ \\
\cmidrule(lr){2-6}

& \multirow{3}{*}{XI-FORM-A}
& DC      & 53/57 & $+4.32$ & $4.07$ \\
&
& Uniform & 56/57 & $+4.23$ & $2.65$ \\
&
& Oracle  & 34/57 & $+0.63$ & $1.80$ \\
\cmidrule(lr){2-6}

& \multirow{3}{*}{XI-FORM-B}
& DC      & 49/57 & $+4.46$ & $4.51$ \\
&
& Uniform & 56/57 & $+4.38$ & $2.90$ \\
&
& Oracle  & 38/57 & $+0.77$ & $1.81$ \\

\midrule

\multirow{9}{*}{Uniform}
& \multirow{3}{*}{XI-FORM}
& DC      & 53/57 & $+4.92$ & $4.31$ \\
&
& Uniform & 57/57 & $+4.46$ & $2.47$ \\
&
& Oracle  & 45/57 & $+1.45$ & $1.79$ \\
\cmidrule(lr){2-6}

& \multirow{3}{*}{XI-FORM-A}
& DC      & 49/57 & $+4.44$ & $4.24$ \\
&
& Uniform & 57/57 & $+3.97$ & $2.55$ \\
&
& Oracle  & 38/57 & $+0.97$ & $1.40$ \\
\cmidrule(lr){2-6}

& \multirow{3}{*}{XI-FORM-B}
& DC      & 46/57 & $+4.17$ & $4.57$ \\
&
& Uniform & 52/57 & $+3.71$ & $2.83$ \\
&
& Oracle  & 36/57 & $+0.70$ & $1.33$ \\

\bottomrule
\end{tabular}

\caption{DomainNet gains over comparison methods across target subsets.
\textit{Win} counts subsets where the solver performs better;
\textit{Avg} and \textit{Std} are accuracy-point differences.}
\label{tab:domainnet_summary}
\end{table}

\begin{figure}
    \centering
    \includegraphics[width=0.8\linewidth]{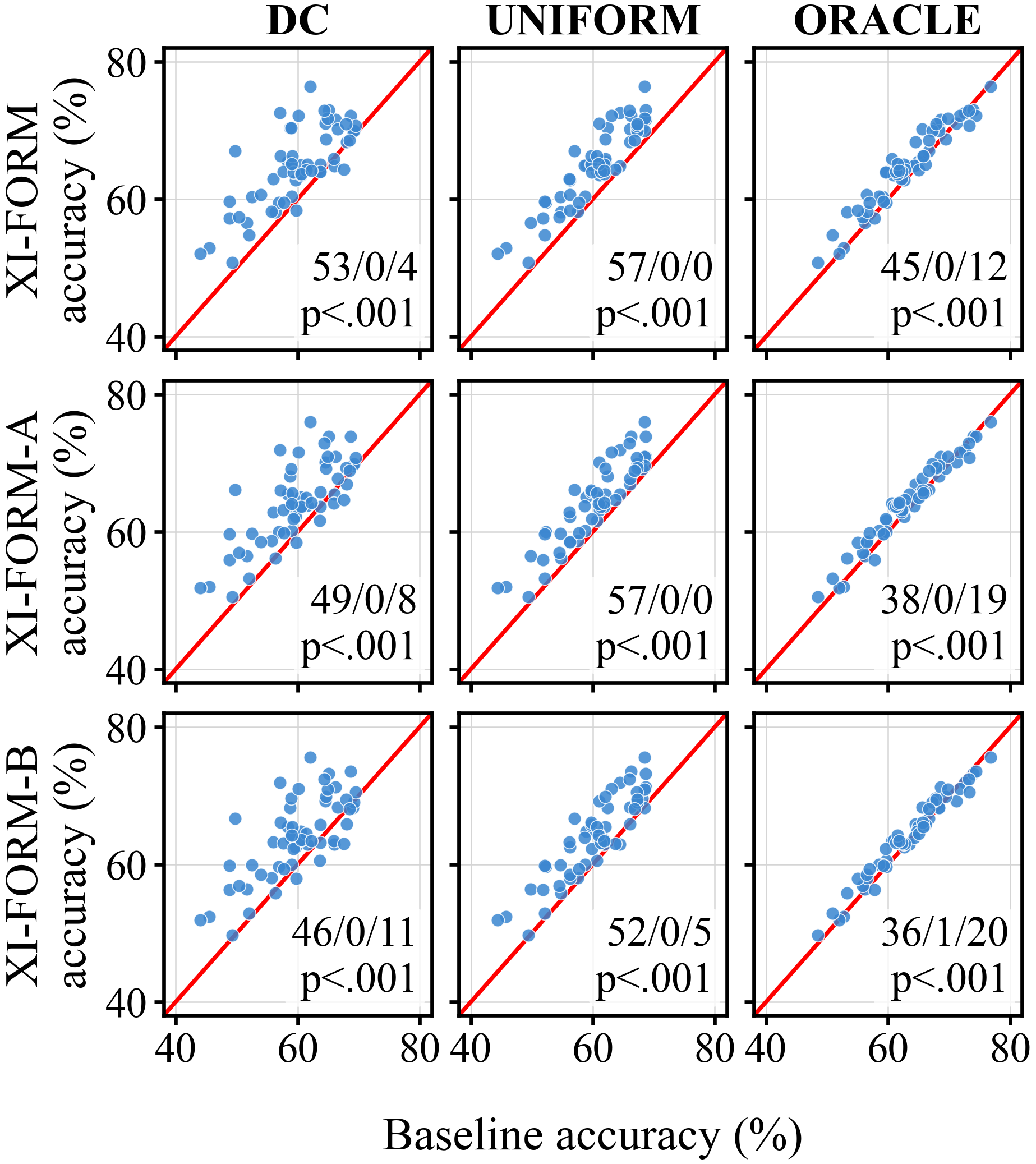}
    \caption{Pairwise DomainNet comparison of the proposed convex solvers vs. DC, Uniform, and Oracle. Each point is a target subset; points above the red diagonal indicate solver wins. Insets show win/tie/loss counts.}
    
    \label{fig:domainnet_pair_plots}
\end{figure}

Across the full experimental suite, the convex solvers consistently improve over
DC, the closest non-convex distribution-weighted baseline, and usually approach
the Oracle reference without access to the true target-mixture weights.
Table~\ref{tab:officehome_uniform} 
reports representative Office-Home results for controlled uniform mixtures in
the all-source setting, covering pairwise and larger
target mixtures; the corresponding single-domain results are
reported in the supplementary material.
The convex formulations improve over Uniform on most mixtures and remain close
to Oracle, whereas DC is less stable across targets.
Table~\ref{tab:domainnet_summary} and
Figure~\ref{fig:domainnet_pair_plots} summarize the DomainNet results over all
controlled target subsets. Under the non-uniform strategy, XI-FORM beats DC on
\(57/57\) subsets and Uniform on \(55/57\), with average gains of \(+5.08\) and
\(+5.00\) accuracy points, respectively. Comparisons with Oracle are tighter,
as Oracle is given the true target composition.

\section{Conclusion, Limitations, and Future Work}
\label{sec:conclusion}

We introduced XI-FORM, a convex information-theoretic framework for
source-free aggregation of fixed experts under the mixture-target setting of
\citet{mansour2008multipleSources,mansour2012renyi}. XI-FORM jointly learns global source weights and instance-level responsibilities under domain-level risk constraints, yielding a globally solvable alternative to the non-convex DC method of
\citet{hoffman2018algorithmsTheoryMSA}, with optimality conditions and
 risk certificates. In controlled mixture experiments, all
methods use the same frozen experts and source-evidence estimates; in these settings, XI-FORM consistently outperforms DC and often 
approaches an oracle with true target-mixture weighs.

The framework has several limitations. First, the exact-mixture assumption excludes target regions outside the convex hull of the source
distributions. Under such mismatch, the guarantee requires an additional term
measuring the target’s distance to the closest source mixture, following
\citet{benDavid2010differentDomains}. Second, routing quality
and certificate tightness depend on the source-evidence estimates. Poor
calibration can increase the alignment terms \(\kappa_t^*\), while the
loss-range factor \(V_t\) may be conservative because a single outlier expert
can loosen the bound even when it receives little responsibility. The
certificate is therefore a valid a posteriori guarantee, but may not tightly reflect realized target risk.

Finally, XI-FORM evaluates all available source experts, so inference cost grows
with the expert pool. Future work should extend the guarantees beyond exact
mixtures and improve scalability through expert pruning, top-\(m\) routing,
distillation, or a learned parametric gate. The learned responsibilities already
have the structure of a mixture-of-experts router and could be used to
initialize, regularize, or certify such a gate \cite{dann2025principled}.

\section*{Acknowledgments}
YM received funding from the European Research Council (ERC) under the European Union's Horizon 2020 research and innovation program (grant agreement No. 882396), by the Israel Science Foundation (1357/24), the Blavatnik foundation at Tel Aviv University and a grant from the Tel Aviv University Center for AI and Data Science (TAD).

\clearpage
\bibliography{ref}

\clearpage
\appendix
\setcounter{secnumdepth}{1}
\setcounter{theorem}{0}
\setcounter{equation}{0}
\counterwithin{equation}{section}
\setcounter{table}{0}
\counterwithin{table}{section}
\setcounter{figure}{0}
\counterwithin{figure}{section}
\section{Channel Capacity as an Oracle Convex Program for Domain Adaptation}
\label{app:oracle-convex-formulation}

We turn to examine the domain adaptation problem from an information-theoretic standpoint. This perspective dates back to \citet{lindley1956measure}, who in 1956 drew a foundational connection between the rate of information transmission and statistical experiments. In essence, an experiment can be viewed as a family of probability distributions $\{ P_\theta : \theta \in \Theta \}$ defined over an observation space $\mathcal X$. Such an experiment is naturally interpreted as a Shannon channel, where the true parameter $\theta$ represents the character being transmitted, and the observed data corresponds to the channel output.
The information rate of an experiment quantifies the expected information gain given a prior distribution over $\Theta$. It is therefore natural to seek a prior that maximizes this rate. In information theory, this maximum is known as the {\it channel capacity}, and priors that achieve it are referred to as {\it optimal}.

More precisely (c.f. the work of \citet{haussler1997minimax},
\citet{krob1997minimax} and references therein), we can characterize the
optimal priors in terms of a Bayes strategy, where the
Kullback-Leibler divergence (KL-divergence)
$$
D_{KL}(P,Q) = \sum_i p_i log \frac{p_i}{q_i}
$$ 
is the loss function: The Shannon information
rate (measured by Mutual Information)
can be interpreted as the minimal Bayes risk when choosing
distribution $P$ with respect to a known prior:
$$
\mathcal{I}(\lambda, P_\lambda) = \mathcal{D}_\lambda(P_\theta) =
\min_P \sum_j \lambda_j D_{KL}(P_{\theta_j}, P)
$$
where \(\lambda \in \simplex_k\) and $P_\lambda = \sum_j \lambda_j
P_{\theta_j}$ is the mixture distribution under the prior $\lambda$,
and $\mathcal{D}_\lambda(P_\theta)$ is the (generalized)
Jensen-Shannon divergence (c.f.~\cite{elyaniv1997agnostic}). The optimal
priors are derived by maximizing the mutual information, which in turn is
the corresponding channel capacity $\mathcal{C}$, thus
yielding a Maximin strategy~\cite{haussler1997minimax, krob1997minimax}
\begin{equation}
\mathcal{C} = \max_\lambda \mathcal{I}(\lambda, P_\lambda) =
\max_\lambda \min_P \sum_j \lambda_j D_{KL}(P_{\theta_j}, P)
\label{eq_ChannelCapacity-Maximin}
\end{equation}

Calculating the channel capacity is a seminal problem in the
Information Theory realm. We adapt the formulation
suggested by Blahut~\cite{ Blahut1974} and (independently) by
Arimoto~\cite{arimoto1972algorithm} who cast channel capacity as a double
maximization problem 

\begin{equation}
    \begin{array}{ll}
        \max_{w} \; \; \max_{Q}& \sum_i^n \sum_j^k w_j p_{i|j} \log \frac{q_{j|i}}{w_j} \\
       s.t. & \sum_j^k w_j = 1 \\
        & \sum_j^k q_{j|i} = 1 \\
        & \forall \; j \;\; w_j \geq 0 \\
        & \forall \; j,i \;\; q_{j|i} \geq 0
    \end{array}
\label{eq_ChannelCapacityProblem}
\end{equation}
The optimal solution can be written explicitly
\begin{eqnarray}
  q_{j|i} &=& \frac{w_j p_{i|j}}{\sum_s^k w_s p_{i|s}} \\
  w_j &=& \frac{\prod_{i=1}^n q_{j\mid i}^{p_{i\mid j}}}
{\sum_{s=1}^k \prod_{i=1}^n q_{s\mid i}^{p_{i\mid s}}}
\end{eqnarray}
The most well-known method to solve this problem is the {\it
Blahut-Arimoto} algorithm, which is an instance of the alternate
maximization method by \citet{csiszar1984information}, where at
each iteration $w$ is fixed and $Q$ is calculated, and then $Q$ is
fixed and $w$ is calculated, until convergence (which is
guaranteed).

This information-theoretic framing not only offers conceptual clarity but also lays the foundation for a principled optimization strategy. By viewing domain adaptation as a constrained information transmission process, we can leverage mutual information as a natural objective while enforcing domain-specific performance guarantees through risk constraints. In what follows, we formalize this connection by casting the domain adaptation problem as a variant of the classical channel capacity formulation.

\subsection{Domain Adaptation as a Constrained Channel Capacity Problem} \label{sec-da-const-channel-capacity}

Building on the information-theoretic perspective introduced above, we now formalize the domain adaptation problem as a variant of the classical channel capacity formulation. In our setting, the goal is to identify a distribution-weighted hypothesis that transmits maximal information about the target domain while satisfying performance constraints across multiple source domains.

To achieve this, we reinterpret the mutual information objective as a measure of the informativeness of a hypothesis under a mixture of domain-specific distributions. The constraints ensure that each hypothesis maintains low expected loss (i.e., risk) on its corresponding domain.

More formally, the domain adaptation problem can be derived from the channel capacity framework by introducing a set of linear constraints over the posterior distribution $Q$, which enforce that the resulting hypothesis $h_w$ performs well on each of the $k$ source domains.\footnote{These constraints ensure that the resulting hypothesis $h_w$ satisfies $\mathcal{L}(P_t,h_w,f) \leq \varepsilon$ for all domains $t$.}
\begin{equation}
\forall \; t \in [1,k] \;\; \sum_{i=1}^n p_{i|t} \sum_{j=1}^k q_{j|i} l_{i|j} \leq \varepsilon
\label{eq-LinearConstraintsForChannelCapacity}
\end{equation}
where $\{l_{i|j} \in (0, M]\}$ are the losses of the $k$ hypotheses over the sample points (i.e., a set of given positive constants).

Incorporating the constraints from Equation~\ref{eq-LinearConstraintsForChannelCapacity} into the classical channel capacity problem leads to the following constrained optimization formulation:
\begin{equation}
    \begin{array}{ll}
        \max_{w} \; \; \max_{Q}& \sum_{i=1}^n \sum_{j=1}^k w_j p_{i|j} \log \frac{q_{j|i}}{w_j} \\
       \text{s.t.} \\
        & \forall \; t \;\; \sum_{i=1}^n p_{i|t} \sum_{j=1}^k q_{j|i} l_{i|j} \leq \varepsilon \\
        & \forall \; i \;\; \sum_{j=1}^k q_{j|i} = 1 \\
        & \sum_{j=1}^k w_j = 1 \\
        & \forall \; j \;\; w_j \geq 0 \\
        & \forall \; j,i \;\; q_{j|i} \geq 0
    \end{array}
\label{eq_ConstChannelCapacityProblem}
\end{equation}

This setting is reminiscent of the \emph{Capacity Expense} problem analyzed by Blahut~\cite{Blahut1974}. However, a key distinction lies in the nature of the constraints: while the classical formulation imposes linear constraints on the channel input (i.e., over $w$), our formulation introduces constraints on the channel output (i.e., over $Q$). This shift significantly increases the complexity of the problem.

Despite this added difficulty, the solution strategy remains structurally similar to the Blahut-Arimoto algorithm, involving alternating optimization over two blocks:
\begin{enumerate}
  \item Fix $Q$ and solve a maximum entropy problem with respect to $w$.
  \item Fix $w$ and solve a linearly constrained maximum likelihood problem with respect to $Q$.
\end{enumerate}
The second step, the constrained optimization over \(Q\), is more intricate because
the risk constraints act directly on the posterior variables. The KKT conditions
for the constrained channel-capacity problem~\eqref{eq_ConstChannelCapacityProblem}
lead to the following formal solution:
\begin{eqnarray}
  q_{j|i} &=& \frac{w_j p_{i|j}}{\lambda_i + l_{i|j} \sum_{t=1}^k \mu_t p_{i|t}}\\
  w_j &=& \frac{\prod_{i=1}^n {q_{j|i}}^{p_{i|j}}}{\sum_{s=1}^k \prod_{i=1}^n {q_{s|i}}^{p_{i|s}}}
\end{eqnarray}
where the sets of Lagrange multipliers $\{\lambda_i\}$ and $\{\mu_t\}$ must be adjusted to satisfy the constraints.

However, this solution depends explicitly on the sample-level loss $\ell_{i\mid j}$.
This requires knowledge of the target function \(f\) at each sample point. This dependency is problematic, as it implies that the optimization relies on ground-truth labels that are typically unavailable in the target domain, undermining the feasibility of the approach in practical domain adaptation scenarios.
This motivates the risk-based relaxation in the main paper's Information-Theoretic Formulation for MSDA section, which replaces sample-level losses by domain-level risks $L_t^j \defeq \E_{x\sim P_t}[l_{\cdot \mid j}]$ available in the source-free setting.

\section{Deferred Proofs and Additional Analysis for the Information-Theoretic Formulation for MSDA}
\label{app:per-domain-kl}

\subsection{Convexity and Feasibility Details}

\begin{proof}[Proof of the Convexity Proposition]
Write
\[
\phi(u,v) \defeq u\log\frac{v}{u}, \qquad u\ge 0,\; v\ge 0,
\]
with the usual continuous extension at zero. Since \(\log\) is concave, its
perspective \(\phi\) is jointly concave on \(\mathbb{R}_+^2\). Since
\(p_{i\mid j}\) is fixed, both \(w_jp_{i\mid j}\) and
\(p_{i\mid j}q_{j\mid i}\) are affine in \((w,Q)\). Therefore
\[
w_j p_{i\mid j}\log\frac{q_{j\mid i}}{w_j}
=
\phi\!\left(w_j p_{i\mid j},\,p_{i\mid j}q_{j\mid i}\right).
\]

and hence
\[
\sum_{i=1}^n\sum_{j=1}^k w_j p_{i\mid j}\log\frac{q_{j\mid i}}{w_j}
=
\sum_{i=1}^n\sum_{j=1}^k
\phi\!\left(w_j p_{i\mid j},\,p_{i\mid j}q_{j\mid i}\right)
\]
is jointly concave in \((w,Q)\).

Next, for each \(t\in[k]\),
\[
\kappa_t(Q,R)
=
\sum_{i=1}^n p_{i\mid t}\,
\KL\!\big(r_{\cdot\mid t}\,\|\,q_{\cdot\mid i}\big)
\]
is jointly convex in \((Q,R)\) by joint convexity of KL divergence, and hence
\[
-\eta\sum_{t=1}^k \kappa_t(Q,R)
\]
is concave. The diagonal reward
\[
\beta\sum_{t=1}^k r_{t\mid t}(\eps-L_t^t)
\]
is linear in \(R\).

Finally, all constraints in~(XI-FORM) are affine: the simplex constraints on
\(w\), \(Q\), and \(R\), together with the risk constraints
\[
\sum_{j=1}^k r_{j\mid t}L_t^j \le \eps
\qquad \forall t\in[k].
\]
Hence the feasible set is convex. Therefore~(XI-FORM) is a convex
optimization problem, i.e., a maximization of a concave objective over a convex
feasible set.
\end{proof}

\begin{proof}[Proof of the Feasible Anchor Proposition]
Fix $\lambda\in\simplex_k$ and define
\[
q^{(\lambda,\tau)}_{j\mid i}
\defeq
\frac{\lambda_j p_{i\mid j}+\tau}
{\sum_{s=1}^k \lambda_s p_{i\mid s}+k\tau},
\qquad \tau\ge 0.
\]
Set $w=\lambda$ and $r_{\cdot\mid t}=\delta_t$ for all $t\in[k]$.

We first verify feasibility for $\tau>0$. Since $\tau>0$, the denominator is
strictly positive for every $i$, and therefore $q^{(\lambda,\tau)}_{j\mid i}\ge 0$
with
\[
\sum_{j=1}^k q^{(\lambda,\tau)}_{j\mid i}
=
\frac{\sum_{j=1}^k (\lambda_j p_{i\mid j}+\tau)}
{\sum_{s=1}^k \lambda_s p_{i\mid s}+k\tau}
=1.
\]
Thus each $q^{(\lambda,\tau)}_{\cdot\mid i}\in\simplex_k$. Also,
$r_{\cdot\mid t}=\delta_t\in\simplex_k$ and $w=\lambda\in\simplex_k$.

It remains to verify the risk constraints. For each $t\in[k]$,
\[
\sum_{j=1}^k r_{j\mid t}L_t^j
=
\sum_{j=1}^k \delta_t(j)\,L_t^j
=
L_t^t
\le \eps
\]
by the assumption that each source expert is $\eps$-good on its own domain. Hence $(w,Q^{(\lambda,\tau)},R)$ is feasible.

If moreover $\lambda_t>0$ for all $t$, then for every sample point $x_i$ in the
empirical support there exists at least one $s$ such that $p_{i\mid s}>0$, and
therefore
\[
\sum_{s=1}^k \lambda_s p_{i\mid s} > 0.
\]
Thus the formula is well defined also at $\tau=0$, and
\[
q^{(\lambda,0)}_{j\mid i}
=
\frac{\lambda_j p_{i\mid j}}{\sum_{s=1}^k \lambda_s p_{i\mid s}}
=
\alpha^{(\lambda)}_{j\mid i},
\]
which is exactly the distribution-weighted posterior.
\end{proof}

\subsection{KKT Characterization of the Optimality Conditions}

For convenience, write the objective of~(XI-FORM) as
\[
\begin{aligned}
\mathcal{J}(w,Q,R)
&=
\sum_{i,j} w_j p_{i\mid j}
\log\frac{q_{j\mid i}}{w_j}
\\
&\quad
-\eta\sum_{t=1}^k \sum_{i=1}^n p_{i\mid t}\,
\KL\!\big(r_{\cdot\mid t}\,\|\,q_{\cdot\mid i}\big)
\\
&\quad
+\beta\sum_{t=1}^k r_{t\mid t}(\eps-L_t^t).
\end{aligned}
\]
Introduce dual variables $\theta_t\ge 0$ for the constraints
$\sum_j r_{j\mid t}L_t^j\le \eps$, and simplex multipliers
$\gamma_i$, $\xi_t$, and $\nu$ for $Q$, $R$, and $w$, respectively. The
Lagrangian is
\[
\begin{aligned}
\mathcal{L}
&=
\sum_{i,j} w_j p_{i\mid j}
\log\frac{q_{j\mid i}}{w_j}
\\
&\quad
-\eta\sum_{t=1}^k\sum_{i=1}^n p_{i\mid t}
\sum_{j=1}^k r_{j\mid t}
\log\frac{r_{j\mid t}}{q_{j\mid i}}
\\
&\quad
+\beta\sum_{t=1}^k r_{t\mid t}
(\eps-L_t^t)
\\
&\quad
-\sum_{t=1}^k \theta_t
\left(
\sum_{j=1}^k r_{j\mid t}L_t^j-\eps
\right)
\\
&\quad
+\sum_{i=1}^n \gamma_i
\left(
\sum_{j=1}^k q_{j\mid i}-1
\right)
\\
&\quad
+\sum_{t=1}^k \xi_t
\left(
\sum_{j=1}^k r_{j\mid t}-1
\right)
+\nu
\left(
\sum_{j=1}^k w_j-1
\right).
\end{aligned}
\]

\paragraph{Stationarity in $R$.}
Collecting the terms depending on $r_{j\mid t}$ and differentiating gives
\[
\begin{aligned}
0={}&-\eta\sum_{i=1}^n p_{i\mid t}
\Big(\log r_{j\mid t}-\log q_{j\mid i}+1\Big)\\
&+\beta\,\mathbf{1}\{j=t\}(\eps-L_t^t)
-\theta_t L_t^j+\xi_t.
\end{aligned}
\]
Using $\sum_i p_{i\mid t}=1$ and defining
\[
A_{jt}(Q)\defeq \sum_{i=1}^n p_{i\mid t}\log q_{j\mid i},
\]
we obtain
\[
\log r_{j\mid t}
=
A_{jt}(Q)-\frac{\theta_t}{\eta}L_t^j
+\frac{\beta}{\eta}\mathbf{1}\{j=t\}(\eps-L_t^t)
+\text{const}(t),
\]
which yields the normalized softmax form
\begin{equation}
\label{eq:app-P2-r}
\begin{aligned}
r^*_{j\mid t}
&\propto
\exp\!\big\{A_{jt}(Q^*)\big\}
\exp\!\Big\{-\frac{\theta_t}{\eta}L_t^j\Big\}\\
&\quad\times
\exp\!\Big\{\frac{\beta}{\eta}\mathbf{1}\{j=t\}(\eps-L_t^t)\Big\}.
\end{aligned}
\end{equation}
This matches the domain-posterior update stated in the main text.

\paragraph{Stationarity in $Q$.}
Differentiating with respect to $q_{j\mid i}$ gives
\[
0
=
\frac{w_j p_{i\mid j}}{q_{j\mid i}}
+\eta\sum_{t=1}^k p_{i\mid t}\frac{r_{j\mid t}}{q_{j\mid i}}
+\gamma_i,
\]
so
\[
q_{j\mid i}
=
-\frac{w_j p_{i\mid j}+\eta\sum_{t=1}^k p_{i\mid t}r_{j\mid t}}{\gamma_i}.
\]
Summing over $j$ and using $\sum_j q_{j\mid i}=1$ together with
$\sum_j r_{j\mid t}=1$ yields
\[
-\gamma_i
=
\sum_{s=1}^k w_s p_{i\mid s}
+\eta\sum_{t=1}^k p_{i\mid t},
\]
hence
\begin{equation}
\label{eq:app-P2-q}
q^*_{j\mid i}
=
\frac{
w^*_j p_{i\mid j}
+\eta\sum_{t=1}^k p_{i\mid t}r^*_{j\mid t}
}{
\sum_{s=1}^k w^*_s p_{i\mid s}
+\eta\sum_{t=1}^k p_{i\mid t}
},
\end{equation}
which matches the instance-responsibility update stated in the main text.

\paragraph{Stationarity in $w$.}
The terms involving $w_j$ are
\[
\sum_{i=1}^n w_j p_{i\mid j}\log q_{j\mid i}
-
\sum_{i=1}^n w_j p_{i\mid j}\log w_j
+\nu w_j.
\]
Differentiating gives
\[
0
=
\sum_{i=1}^n p_{i\mid j}\log q_{j\mid i}
-\sum_{i=1}^n p_{i\mid j}\log w_j
-\sum_{i=1}^n p_{i\mid j}
+\nu.
\]
Since $\sum_i p_{i\mid j}=1$, this becomes
\[
\log w_j
=
\sum_{i=1}^n p_{i\mid j}\log q_{j\mid i}
+\nu-1,
\]
and therefore
\begin{equation}
\label{eq:app-P2-w}
w^*_j
=
\frac{
\exp\!\big(\sum_{i=1}^n p_{i\mid j}\log q^*_{j\mid i}\big)
}{
\sum_{s=1}^k \exp\!\big(\sum_{i=1}^n p_{i\mid s}\log q^*_{s\mid i}\big)
},
\end{equation}
which matches the global-weight update stated in the main text.
\qedhere

\subsection{Limit $\eta \to 0$}

\begin{proof}[Proof of the Posterior Recovery Proposition]
From the instance-responsibility stationarity condition, for every $\eta>0$ and every
$i,j$,
\[
q^{(\eta)}_{j\mid i}
=
\frac{
w^{(\eta)}_j p_{i\mid j}
+
\eta\sum_{t=1}^k p_{i\mid t}r^{(\eta)}_{j\mid t}
}{
\sum_{s=1}^k w^{(\eta)}_s p_{i\mid s}
+
\eta\sum_{t=1}^k p_{i\mid t}
}.
\]
Since each $r^{(\eta)}_{\cdot\mid t}\in\simplex_k$, we have
$0\le r^{(\eta)}_{j\mid t}\le 1$, hence
\[
0
\le
\sum_{t=1}^k p_{i\mid t}r^{(\eta)}_{j\mid t}
\le
\sum_{t=1}^k p_{i\mid t}.
\]
Therefore, for fixed $i,j$,
\[
q^{(\eta)}_{j\mid i}
=
\frac{
w^{(\eta)}_j p_{i\mid j}+O(\eta)
}{
\sum_{s=1}^k w^{(\eta)}_s p_{i\mid s}+O(\eta)
}.
\]
By assumption, $w^{(\eta)}\to \bar w$ and
\[
\sum_{s=1}^k \bar w_s p_{i\mid s} > 0.
\]
Hence the denominator stays strictly positive for all sufficiently small $\eta$,
so the quotient is well defined. Taking $\eta\to 0$ yields
\[
q^{(\eta)}_{j\mid i}
\to
\frac{\bar w_j p_{i\mid j}}{\sum_{s=1}^k \bar w_s p_{i\mid s}}
,
\]
which is the distribution-weighted posterior induced by the limiting mixture
$\bar w$.
\end{proof}

\subsection{Interpretation of the KL-alignment parameter}
\label{app:p2-eta-remark}

\begin{remark}
The KL-alignment parameter $\eta$ interpolates between two extremes.
As $\eta\to 0$, alignment vanishes and the solution recovers the unsmoothed
distribution-weighted posterior,
yielding the classical
distribution-weighted routing induced by $w$.
As $\eta\to\infty$, instance-specific evidence is suppressed and the
responsibilities converge to the normalized domain-level mixture
\[
q_{\cdot\mid i}
=
\sum_{t=1}^k \tilde p_{t\mid i}\,r_{\cdot\mid t},
\qquad
\tilde p_{t\mid i}
\defeq
\frac{p_{i\mid t}}{\sum_{s=1}^k p_{i\mid s}}.
\]
Thus $\eta$ controls the trade-off between instance-level routing and
domain-level alignment.
\end{remark}

\subsection{A Posteriori Certificate}

\begin{lemma}[Centered Hölder inequality]
\label{lem:zero-sum-holder}
Let $v\in\mathbb{R}^k$ satisfy $\sum_{j=1}^k v_j=0$, and let
$u\in\mathbb{R}^k$. Then
\[
\sum_{j=1}^k v_j u_j
\le
\frac{\max_j u_j-\min_j u_j}{2}\,\|v\|_1.
\]
\end{lemma}

\begin{proof}
Set
\[
c \defeq \frac{\max_j u_j+\min_j u_j}{2},
\qquad
u' \defeq u-c\mathbf{1}.
\]
Since $\sum_j v_j=0$, we have
\[
\langle v,u\rangle = \langle v,u'\rangle.
\]
By construction,
\[
\|u'\|_\infty
\le
\frac{\max_j u_j-\min_j u_j}{2}.
\]
Applying Hölder's inequality gives
\[
\langle v,u\rangle
=
\langle v,u'\rangle
\le
\|v\|_1\,\|u'\|_\infty
\le
\frac{\max_j u_j-\min_j u_j}{2}\,\|v\|_1,
\]
as claimed.
\end{proof}

\begin{proof}[Proof of the Performance Bound Theorem]
Fix $t\in[k]$. Since $L(\cdot,f(x_i))$ is convex and
\[
h^*(x_i)=\sum_{j=1}^k q^*_{j\mid i}\,h_j(x_i),
\]
Jensen's inequality gives
\[
L(P_t,h^*,f)
\le
\sum_{i=1}^n p_{i\mid t}\sum_{j=1}^k q^*_{j\mid i}\,\ell_{i\mid j}.
\]
Add and subtract the anchored risk
$\sum_{j=1}^k r^*_{j\mid t}L_t^j$:
\[
L(P_t,h^*,f)
\le
\sum_{j=1}^k r^*_{j\mid t}L_t^j
+
\sum_{i=1}^n p_{i\mid t}
\sum_{j=1}^k
\big(q^*_{j\mid i}-r^*_{j\mid t}\big)\ell_{i\mid j}.
\]
The first term is at most $\eps$ by feasibility of~(XI-FORM). For the second
term, note that for each fixed $i$,
\[
\sum_{j=1}^k \big(q^*_{j\mid i}-r^*_{j\mid t}\big)=0.
\]
Applying Lemma~\ref{lem:zero-sum-holder} with
$v_j=q^*_{j\mid i}-r^*_{j\mid t}$ and $u_j=\ell_{i\mid j}$ yields
\[
\sum_{j=1}^k
\big(q^*_{j\mid i}-r^*_{j\mid t}\big)\ell_{i\mid j}
\le
\frac{\rho(x_i)}{2}\,
\big\|q^*_{\cdot\mid i}-r^*_{\cdot\mid t}\big\|_1,
\]
where
\[
\rho(x_i)\defeq \max_j \ell_{i\mid j}-\min_j \ell_{i\mid j}.
\]
Hence
\[
L(P_t,h^*,f)
\le
\eps
+
\frac12
\sum_{i=1}^n p_{i\mid t}\,
\rho(x_i)\,
\big\|q^*_{\cdot\mid i}-r^*_{\cdot\mid t}\big\|_1.
\]
Using Cauchy--Schwarz under $P_t$,
\[
\sum_{i=1}^n p_{i\mid t}\,
\rho(x_i)\,
\big\|q^*_{\cdot\mid i}-r^*_{\cdot\mid t}\big\|_1
\le
V_t
\sqrt{
\sum_{i=1}^n p_{i\mid t}\,
\big\|q^*_{\cdot\mid i}-r^*_{\cdot\mid t}\big\|_1^2
},
\]
where
\[
V_t \defeq \sqrt{\E_{x\sim P_t}[\rho(x)^2]}.
\]
By Pinsker's inequality,
\[
\|q-r\|_1^2 \le 2\,\KL(r\,\|\,q),
\]
so pointwise
\[
\big\|q^*_{\cdot\mid i}-r^*_{\cdot\mid t}\big\|_1^2
\le
2\,\KL\!\big(r^*_{\cdot\mid t}\,\|\,q^*_{\cdot\mid i}\big).
\]
Averaging over $i\sim P_t$ gives
\[
\sum_{i=1}^n p_{i\mid t}\,
\big\|q^*_{\cdot\mid i}-r^*_{\cdot\mid t}\big\|_1^2
\le
2\,\kappa_t^*.
\]
Substituting the last two displays into the previous bound yields
\[
L(P_t,h^*,f)
\le
\eps+\frac{1}{\sqrt2}\,V_t\sqrt{\kappa_t^*},
\]
which proves the per-domain performance bound stated in the main text.

Finally, for any mixture $P_\lambda=\sum_{t=1}^k \lambda_t P_t$,
linearity of expectation gives
\[
L(P_\lambda,h^*,f)
=
\sum_{t=1}^k \lambda_t L(P_t,h^*,f)
\le
\eps+\sum_{t=1}^k \lambda_t \frac{1}{\sqrt2}\,V_t\sqrt{\kappa_t^*},
\]
which is exactly the mixture performance bound stated in the main text.
\end{proof}

\section{Extreme-Regime Analysis for XI-FORM}
\label{app:extreme-regimes}

We record three regimes in which the alignment term
\[
\kappa_t(Q,R)
=
\sum_{i=1}^n p_{i\mid t}\,
\KL\!\big(r_{\cdot\mid t}\,\|\,q_{\cdot\mid i}\big)
\]
admits a particularly transparent interpretation.

\paragraph{Identical domains.}
Assume that all source domains coincide:
\[
D_1=\cdots=D_k=:D,
\qquad\text{hence}\qquad
P_1=\cdots=P_k=:P.
\]
Then $p_{i\mid t}=p_i$ and $L_t^j=L^j$ for all $t,j$. Under
the source-quality assumption, each expert is $\eps$-good on $P$, so
\[
L^j=L(P,h_j,f)\le \eps
\qquad\forall j\in[k].
\]
Let $z\in\simplex_k$ be arbitrary, and set
\[
r_{\cdot\mid t}=z
\qquad \forall t\in[k],
\qquad
q_{\cdot\mid i}=z
\qquad \forall i\in[n].
\]
Then for each $t$,
\[
\sum_{j=1}^k r_{j\mid t}L_t^j
=
\sum_{j=1}^k z_j L^j
\le
\eps,
\]
so the point is feasible, and moreover
\[
\kappa_t(Q,R)
=
\sum_{i=1}^n p_i\,\KL(z\,\|\,z)
=
0.
\]
Hence the Performance Bound theorem yields
\[
L(P,h,f)\le \eps.
\]
Thus, under identical domains, exact level $\eps$ is achieved by an explicit
zero-KL feasible construction.

\paragraph{Hard-disjoint sources (exact support separation).}
Assume there exists a partition
\[
\{1,\dots,n\}=\bigsqcup_{t=1}^k \mathcal{I}_t
\]
such that
Equivalently,
\begin{equation}
\label{eq:P2-hard-disjoint}
\begin{aligned}
p_{i\mid t}>0
&\iff i\in\mathcal{I}_t,
\\
p_{i\mid t}p_{i\mid s}
&=0
\qquad \text{for all } s\neq t.
\end{aligned}
\end{equation}Let $z_t\in\simplex_k$ be any feasible domain posterior for domain $D_t$, i.e.,
\[
\sum_{j=1}^k z_{j\mid t}L_t^j\le \eps.
\]
Under the source-quality assumption, one may always take $z_t=\delta_t$. Define
\[
r_{\cdot\mid t}=z_t
\qquad \forall t\in[k],
\qquad
q_{\cdot\mid i}=z_t
\qquad \text{for } i\in\mathcal{I}_t.
\]
This point is feasible by construction. Moreover, for fixed $t$, only indices
$i\in\mathcal{I}_t$ contribute to $\kappa_t(Q,R)$, and on those indices
$q_{\cdot\mid i}=r_{\cdot\mid t}=z_t$, so
\[
\kappa_t(Q,R)
=
\sum_{i\in\mathcal{I}_t} p_{i\mid t}\,\KL(z_t\,\|\,z_t)
=
0.
\]
Therefore the Performance Bound theorem gives
\[
L(P_t,h,f)\le \eps
\qquad\forall t\in[k].
\]
Thus the hard-disjoint regime also admits exact collapse to level $\eps$.

\paragraph{Approximately-disjoint sources (small overlap).}
Assume each instance has a dominant domain $t(i)$ such that
\[
p_{i\mid t(i)}\ge 1-\alpha,
\qquad
\sum_{s\neq t(i)} p_{i\mid s}\le \alpha,
\]
for some small $\alpha>0$. Consider the feasible construction
\[
r_{\cdot\mid t}=\delta_t
\qquad \forall t\in[k],
\]
and
\[
q_{\cdot\mid i}
=
(1-\alpha)\,\delta_{t(i)}+\alpha\,U_k,
\qquad
U_k=\Bigl(\frac1k,\dots,\frac1k\Bigr).
\]
Feasibility follows from the source-quality assumption, since
\[
\sum_{j=1}^k r_{j\mid t}L_t^j
=
L_t^t
\le \eps
\qquad \forall t\in[k].
\]

Define the actual overlap mass of domain $D_t$ by
\[
\gamma_t
\defeq
\sum_{i:\,t(i)\neq t} p_{i\mid t}.
\]
Then
\[
\kappa_t(Q,R)
=
(1-\gamma_t)\log\frac{1}{1-\alpha+\alpha/k}
+
\gamma_t\log\frac{k}{\alpha}.
\]
If $\alpha\le \tfrac12$, then
\[
\log\frac{1}{1-\alpha+\alpha/k}\le 2\alpha,
\]
hence
\[
\kappa_t(Q,R)
\le
2\alpha+\gamma_t\log\frac{k}{\alpha}.
\]
Applying the Performance Bound theorem yields
\[
L(P_t,h,f)
\le
\eps
+
\frac{1}{\sqrt2}\,
V_t
\sqrt{2\alpha+\gamma_t\log\frac{k}{\alpha}}.
\]
Thus the hard-disjoint exact-collapse result degrades smoothly under small
overlap.

If, in addition, all experts are $\eps$-good on domain $D_t$, i.e.,
\[
L(P_t,h_j,f)\le \eps
\qquad \forall j\in[k],
\]
then by boundedness of the loss ($0\le \ell_{i\mid j}\le M$),
\[
\rho(x_i)^2
\le
M\,\rho(x_i)
\le
M\sum_{j=1}^k \ell_{i\mid j},
\]
and therefore
\[
V_t^2
=
\E_{x\sim P_t}[\rho(x)^2]
\le
M\sum_{j=1}^k L(P_t,h_j,f)
\le
Mk\eps.
\]
Hence
\[
V_t\le \sqrt{Mk\eps},
\]
and consequently
\[
L(P_t,h,f)
\le
\eps
+
\sqrt{\frac{Mk\eps}{2}}\,
\sqrt{2\alpha+\gamma_t\log\frac{k}{\alpha}}.
\]

\section{Deferred Analysis for the XI-FORM Variants Section}
\label{app:P2-variants}

This appendix provides the deferred optimality conditions, performance
guarantees, and additional interpretation for the two variants introduced in
the main paper's XI-FORM Variants section. Recall the achieved per-domain alignment
\[
\kappa_t(Q,R)
\defeq
\sum_{i=1}^n p_{i\mid t}\,
D_{\mathrm{KL}}\!\left(r_{\cdot\mid t}\,\|\,q_{\cdot\mid i}\right),
\qquad t\in[k],
\]
and the a posteriori certificate of the Performance Bound theorem:
\[
L(P_t,h^*,f)
\le
\varepsilon
+
\frac{1}{\sqrt{2}}\,V_t\sqrt{\kappa_t^*},
\qquad
\kappa_t^*=\kappa_t(Q^*,R^*).
\]
The variants differ only in how the alignment residuals
\(\{\kappa_t(Q,R)\}_{t=1}^k\) are aggregated in the optimization objective.

\subsection{Worst-case alignment: XI-FORM-A}
\label{app:P2A}

XI-FORM-A replaces the average alignment penalty in~(XI-FORM) by the
worst-domain alignment. Its epigraph form, given in~(XI-FORM-A), introduces
a scalar \(s\) and constraints \(\kappa_t(Q,R)\le s\) for all \(t\in[k]\).
Since \(\max_t \kappa_t(Q,R)\) is convex, and since the remaining constraints
are those of~(XI-FORM), XI-FORM-A remains a convex optimization problem:
it maximizes a concave objective over a convex feasible set.

\paragraph{KKT characterization.}
Let \(\mu_t\ge 0\) denote the Lagrange multiplier associated with the epigraph
constraint \(\kappa_t(Q,R)\le s\). Stationarity with respect to \(s\) gives
\[
    \sum_{t=1}^k \mu_t = \eta .
\]
Thus, XI-FORM-A has the same KKT structure as~(XI-FORM), except that the
single alignment penalty \(\eta\) is replaced by domain-specific multipliers
\(\mu_t\). By complementary slackness,
\[
    \mu_t\bigl(\kappa_t(Q^*,R^*)-s^*\bigr)=0,
\]
so \(\mu_t\) can be positive only for domains attaining the worst alignment,
\[
    \kappa_t(Q^*,R^*)=s^*
    =
    \max_{u\in[k]}\kappa_u(Q^*,R^*).
\]

The resulting closed-form optimality conditions are as follows. Define
\[
    A_{jt}(Q)\defeq \sum_{i=1}^n p_{i\mid t}\log q_{j\mid i}.
\]
The global weights satisfy the same expression as the main text's global-weight update:
\begin{equation}
\label{eq:P2A-w}
    w_j^*
    =
    \frac{
    \exp\!\left(\sum_{i=1}^n p_{i\mid j}\log q_{j\mid i}^*\right)
    }{
    \sum_{s=1}^k
    \exp\!\left(\sum_{i=1}^n p_{i\mid s}\log q_{s\mid i}^*\right)
    } .
\end{equation}
The instance responsibilities are
\begin{equation}
\label{eq:P2A-q}
    q_{j\mid i}^*
    =
    \frac{
    w_j^*p_{i\mid j}
    +
    \sum_{t=1}^k \mu_t p_{i\mid t} r_{j\mid t}^*
    }{
    \sum_{s=1}^k w_s^*p_{i\mid s}
    +
    \sum_{t=1}^k \mu_t p_{i\mid t}
    } .
\end{equation}
For every active domain \(t\) with \(\mu_t>0\), the domain posterior satisfies
\begin{equation}
\label{eq:P2A-r}
    r_{j\mid t}^*
    \propto
    \exp\!\left\{
        A_{jt}(Q^*)
        -
        \frac{\theta_t}{\mu_t}L_t^j
        +
        \frac{\beta}{\mu_t}
        \mathbf{1}\{j=t\}(\varepsilon-L_t^t)
    \right\},
\end{equation}
where \(\theta_t\ge 0\) is the multiplier of the risk constraint
\(\sum_j r_{j\mid t}L_t^j\le \varepsilon\). If \(\mu_t=0\), the alignment term
does not affect domain \(t\); the corresponding \(r_{\cdot\mid t}\) is then
determined by the remaining simplex, risk, and diagonal-reward terms, or
equivalently by a limiting form of~\eqref{eq:P2A-r} as \(\mu_t\downarrow 0\).

\paragraph{Interpretation.}
XI-FORM-A generally has a different optimizer from~(XI-FORM). The base
formulation penalizes the sum \(\sum_t\kappa_t(Q,R)\), and therefore improves
alignment on average across domains. XI-FORM-A penalizes only the maximum
alignment residual and therefore concentrates the available alignment effort on
the bottleneck domain or domains. The two formulations coincide only in special
symmetric or degenerate cases, for example when the active domains induce the
same effective weighting as the summed penalty, or when a common feasible
solution achieves \(\kappa_t(Q,R)=0\) for all \(t\).

\paragraph{Performance guarantee.}
Applying the Performance Bound theorem to the optimizer of XI-FORM-A gives, for each
\(t\in[k]\),
\[
L(P_t,h^*,f)
\le
\varepsilon
+
\frac{1}{\sqrt{2}}V_t\sqrt{\kappa_t^*}.
\]
Therefore, for any unknown target mixture
\(P_\lambda=\sum_{t=1}^k\lambda_tP_t\),
\begin{equation}
\label{app:eq:P2A-bound}
\sup_{\lambda\in\simplex_k} L(P_\lambda,h^*,f)
=
\max_{t\in[k]} L(P_t,h^*,f)
\le
\varepsilon
+
\max_{t\in[k]}
\frac{1}{\sqrt{2}}V_t\sqrt{\kappa_t^*}.
\end{equation}
Thus XI-FORM-A directly targets the worst-domain risk-relevant residual. The
factor \(V_t\) is important in this minimax setting: it prevents the certificate
from being dominated by domains on which the experts agree pointwise, even if
the achieved alignment \(\kappa_t^*\) is not small. In particular, when
\(V_t=0\), the residual for domain \(t\) vanishes regardless of alignment.

\subsection{Target-adaptive weighting: XI-FORM-B}
\label{app:P2B}

XI-FORM-B uses unlabeled target samples to form a plug-in proxy for the target
mixture. For each instance \(i\), define
\begin{equation}
\label{eq:m6B-ptilde}
\tilde p_{t\mid i}
\defeq
\frac{p_{i\mid t}}{\sum_{s=1}^k p_{i\mid s}},
\qquad
\tilde p_t
\defeq
\frac{1}{n}\sum_{i=1}^n \tilde p_{t\mid i}
=
\frac{1}{n}\sum_{i=1}^n
\frac{p_{i\mid t}}{\sum_{s=1}^k p_{i\mid s}} .
\end{equation}
The uniform alignment penalty is replaced by the target-weighted penalty
\begin{equation}
\label{eq:m6B-weighted-penalty}
-\eta\sum_{t=1}^k\kappa_t(Q,R)
\quad\longrightarrow\quad
-\eta\sum_{t=1}^k \tilde p_t\,\kappa_t(Q,R).
\end{equation}
Since \(\tilde p_t\ge 0\), the weighted sum
\(\sum_t\tilde p_t\kappa_t(Q,R)\) is convex, and therefore XI-FORM-B remains a
convex optimization problem.

\paragraph{KKT characterization.}
XI-FORM-B has the same KKT structure as~(XI-FORM), except that the alignment
penalty \(\eta\) is replaced in domain \(t\) by the target-adaptive coefficient
\(\eta\tilde p_t\). Consequently, the global weights are again
\begin{equation}
\label{eq:P2B-w}
    w_j^*
    =
    \frac{
    \exp\!\left(\sum_{i=1}^n p_{i\mid j}\log q_{j\mid i}^*\right)
    }{
    \sum_{s=1}^k
    \exp\!\left(\sum_{i=1}^n p_{i\mid s}\log q_{s\mid i}^*\right)
    } .
\end{equation}
The instance responsibilities are
\begin{equation}
\label{eq:P2B-q}
    q_{j\mid i}^*
    =
    \frac{
    w_j^*p_{i\mid j}
    +
    \eta\sum_{t=1}^k \tilde p_t p_{i\mid t} r_{j\mid t}^*
    }{
    \sum_{s=1}^k w_s^*p_{i\mid s}
    +
    \eta\sum_{t=1}^k \tilde p_t p_{i\mid t}
    } .
\end{equation}
For domains with \(\tilde p_t>0\), the domain posterior satisfies
\begin{equation}
\label{eq:P2B-r}
    r_{j\mid t}^*
    \propto
    \exp\!\left\{
        A_{jt}(Q^*)
        -
        \frac{\theta_t}{\eta\tilde p_t}L_t^j
        +
        \frac{\beta}{\eta\tilde p_t}
        \mathbf{1}\{j=t\}(\varepsilon-L_t^t)
    \right\}.
\end{equation}
If \(\tilde p_t=0\), domain \(t\) receives no alignment penalty in XI-FORM-B;
the corresponding posterior is determined only by the remaining feasibility and
diagonal-reward terms, or by the limiting form of~\eqref{eq:P2B-r} as
\(\tilde p_t\downarrow 0\).

\paragraph{Interpretation.}
XI-FORM-B generally has a different optimizer from~(XI-FORM). The base
formulation is distribution-agnostic and penalizes all domains uniformly, while
XI-FORM-B concentrates alignment effort on domains with larger estimated target
mass \(\tilde p_t\), and downweights domains that appear rare under the target
sample. The two formulations coincide, up to a rescaling of \(\eta\), when
\(\tilde p_t\) is uniform across domains; more generally, they coincide whenever
the plug-in weights induce the same effective domain weighting.

\paragraph{Performance guarantee.}
Define the achieved per-domain residual
\[
    a_t^*
    \defeq
    \frac{1}{\sqrt{2}}V_t\sqrt{\kappa_t^*}
    \ge 0 .
\]
By the Performance Bound theorem, for any target mixture
\(\lambda\in\simplex_k\),
\[
L(P_\lambda,h^*,f)
\le
\varepsilon+\sum_{t=1}^k\lambda_t a_t^* .
\]
Let \(\tilde p\in\simplex_k\) be the plug-in estimate of \(\lambda\). Since both
\(\lambda\) and \(\tilde p\) lie in the simplex,
\[
    \sum_{t=1}^k(\lambda_t-\tilde p_t)=0.
\]
Thus
\[
\sum_{t=1}^k\lambda_t a_t^*
=
\sum_{t=1}^k\tilde p_t a_t^*
+
\sum_{t=1}^k(\lambda_t-\tilde p_t)a_t^* .
\]
Applying Lemma~\ref{lem:zero-sum-holder} yields
\[
\sum_{t=1}^k(\lambda_t-\tilde p_t)a_t^*
\le
\frac{\max_{t\in[k]}a_t^*-\min_{t\in[k]}a_t^*}{2}
\,
\|\lambda-\tilde p\|_1 .
\]
Therefore,
\begin{equation}
\label{app:eq:P2B-bound}
\begin{aligned}
L(P_\lambda,h^*,f)
&\le
\varepsilon
+\sum_{t=1}^k \tilde p_t a_t^*
\\
&\quad
+\frac{
\max_{t\in[k]}a_t^*
-\min_{t\in[k]}a_t^*
}{2}
\|\lambda-\tilde p\|_1 .
\end{aligned}
\end{equation}
Equation~\eqref{app:eq:P2B-bound} is the plug-in bound for XI-FORM-B, with an
explicit correction for target-mixture estimation error. This centered
correction is no larger than the coarser
\(\|\lambda-\tilde p\|_1\max_t a_t^*\) bound, and can be much smaller when the
achieved residuals \(\{a_t^*\}_{t=1}^k\) are nearly uniform across domains.

\paragraph{Why the tightening matters.}
The refinement in~\eqref{app:eq:P2B-bound} is important in the target-adaptive
setting. Unlike XI-FORM-A, which protects against the worst possible mixture,
XI-FORM-B aims to concentrate the guarantee around domains likely under the
target distribution. A correction term based only on \(\max_t a_t^*\) may be
dominated by a single rare or atypical domain, even if the remaining domains
behave similarly. By contrast, the centered correction depends on the range of
the achieved residuals, and is small whenever these residuals are nearly uniform.
The factor \(V_t\) further sharpens the certificate by scaling alignment error
by pointwise expert disagreement within each domain. Thus, domains on which the
experts produce nearly identical losses contribute little to the bound,
regardless of the magnitude of \(\kappa_t^*\).

\paragraph{Asymptotic justification.}
Under standard mixture sampling and mild calibration assumptions, for example
\(\mathbb{E}[\tilde p_{t\mid i}]=\lambda_t\), the empirical average
\[
    \tilde p_t
    =
    \frac{1}{n}\sum_{i=1}^n \tilde p_{t\mid i}
\]
converges to \(\lambda_t\) as \(n\to\infty\). Consequently,
\(\|\lambda-\tilde p\|_1\to 0\) almost surely. In this regime, the correction
term in~\eqref{app:eq:P2B-bound} vanishes and the bound converges to
\[
L(P_\lambda,h^*,f)
\le
\varepsilon
+
\sum_{t=1}^k
\lambda_t
\frac{1}{\sqrt{2}}V_t\sqrt{\kappa_t^*},
\]
which is exactly the mixture-weighted a posteriori certificate obtained from
the Performance Bound theorem under the true target mixture.

\subsection{Discussion: comparing XI-FORM, XI-FORM-A, and XI-FORM-B}
\label{app:P2-variants-discussion}

The three formulations XI-FORM, XI-FORM-A, and XI-FORM-B are built around the
same refined, risk-aware per-domain certificate
\[
    \frac{1}{\sqrt{2}}V_t\sqrt{\kappa_t^*},
\]
and differ primarily in how these per-domain residuals are aggregated and
emphasized.

The base formulation~(XI-FORM) is distribution-agnostic. It yields
per-domain guarantees that can be aggregated \emph{post hoc} for any target
mixture \(\lambda\), without assuming knowledge of \(\lambda\) at optimization
time. This makes it appropriate when the learner wants a single robust routing
rule without committing to either a worst-case or a target-adaptive weighting.

XI-FORM-A is preferable when one seeks a minimax guarantee uniform over all
possible mixtures. Its objective focuses the alignment penalty on the
worst-aligned domain or domains, which is appropriate when no reliable estimate
of the target mixture is available. The expert-disagreement factor \(V_t\) is
particularly important in this setting, since it prevents the worst-case
certificate from being dominated by domains on which the experts agree
pointwise.

XI-FORM-B is preferable when a reliable proxy \(\tilde p\) for the target mixture
is available from unlabeled target samples. It focuses alignment on the dominant
components of the estimated target distribution, while the correction term
in~\eqref{app:eq:P2B-bound} accounts explicitly for estimation error. As the proxy
becomes consistent, this correction vanishes and the XI-FORM-B certificate
converges to the mixture-weighted aggregation of the base XI-FORM per-domain
bounds.

Together, the three variants provide a coherent family of guarantees trading off
robustness, adaptivity, and prior knowledge. They also share the same behavior
in domain-degenerate regimes: when the sources are identical and the experts
produce identical pointwise losses, so that \(V_t=0\), the residual terms vanish
and all three formulations collapse to the sharp guarantee
\[
    L(P_\lambda,h,f)\le \varepsilon,
\]
independently of the achieved alignment quality.

\section{Additional Experimental Details}
\label{app:additional_experiments}

This appendix gives implementation details and additional results for
the main paper's Experiments section: source-expert training, source-evidence estimation,
target construction, solver reporting, target-source experiments, DomainNet,
cross-entropy variants, and compute resources.

\subsection{Source-Evidence Estimation}
\label{app:density_details}

The source-evidence matrix \(P\) is computed in a preprocessing stage and treated
as fixed input to the aggregation solvers. For each benchmark, we extract visual
features using an ImageNet-pretrained ResNet-50 with the classification head removed.
Images are resized to \(224\times224\) and normalized using ImageNet statistics. The
extracted features are standardized and projected to a 64-dimensional latent space
using PCA with whitening. The scaler and PCA are fit on a balanced feature set
obtained by sampling the same number of feature vectors from each source domain, so
that the projection is not dominated by the largest domains.

In the latent space, we fit one Gaussian mixture model per source domain, selecting
the number of components separately by BIC over \(\{2,5,10,20,50\}\), using the same
covariance regularization. The resulting log-likelihood scores are divided by a
temperature parameter \(T=5\), shifted for numerical stability, exponentiated, and
normalized column-wise to obtain \(P\). Thus, each column of \(P\) defines a
normalized source-evidence distribution over the evaluation samples for one source
domain.

This preprocessing stage is conceptually separate from the proposed method. The paper
does not introduce a new density estimator; rather, the proposed convex formulations
operate on fixed source predictions and fixed source-evidence scores once these
quantities are available. The empirical framework is therefore not tied to a single
density-estimation procedure, although all visual experiments in this work use the
ResNet--PCA--GMM pipeline described above.

\subsection{Target-Mixture Construction}
\label{app:target_mixture_construction}

Synthetic target mixtures are constructed from held-out evaluation samples. For a
target-domain subset \(S\) and a prescribed mixture vector \(\lambda\in\Delta_{|S|}\),
we sample examples from the held-out blocks of the domains in \(S\) according to
the desired proportions. This produces controlled target sets whose true mixture
coefficients are known by construction.

The total number of target samples is determined by the available held-out samples
in the participating domains. Because the domains have different held-out set sizes,
enforcing a prescribed ratio may require subsampling the larger domains. For
example, under a uniform mixture, the target size is limited by the smallest
available held-out block among the participating domains. More generally, for
domain counts \(\{N_t:t\in S\}\) and mixture weights \(\{\lambda_t:t\in S\}\), the
largest feasible mixture size is constrained by
\[
N_{\mathrm{mix}}
\le
\min_{t\in S:\lambda_t>0}
\left\lfloor \frac{N_t}{\lambda_t} \right\rfloor .
\]
We therefore choose the largest feasible target size satisfying the prescribed
mixture proportions, with an additional cap in larger experiments to keep the
solver sweeps computationally tractable. Consequently, target-mixture sizes may
differ across domain subsets and mixture configurations.

For each constructed target mixture, the aggregation methods receive the
source-expert prediction tensor \(\Psi\in\mathbb{R}^{n\times k\times C}\) and the
empirical source-evidence matrix \(P\in\mathbb{R}^{n\times k}\) on the unlabeled
target samples. Held-out target labels are not provided to the solvers and are used only for
retrospective evaluation and best-over-grid reporting. In the all-source setting used in the main text,
the columns of \(\Psi\) and \(P\) include all available source experts. In the
target-sources-only setting reported below, these columns are restricted to the
domains that compose the synthetic target mixture.

The oracle reference uses the true mixture weights. These weights are used only
for reporting oracle baselines and diagnostic comparisons, and are not provided
to the proposed solvers. Since each target set is realized by finite subsampling
from held-out domain blocks, oracle values should be interpreted within each
realized target construction rather than as population-level quantities shared
across different mixture settings.

\subsection{Solver Configuration and Reporting Protocol}
\label{app:solver_details}

The aggregation stage takes as input the source-expert softmax predictions
\(\Psi\) and the empirical source-evidence matrix \(P\) on unlabeled target samples;
held-out target labels are not provided to the solvers. The solver-side
constraint matrix is computed from precomputed source-side losses. For
\(0\)-\(1\)-based experiments, the entry \(L_{j,t}\) is the empirical error of
source expert \(j\) with respect to source/calibration domain \(t\):
\[
L_{j,t}
=
\frac{1}{|V_t|}\sum_{(x,y)\in V_t}\ell(h_j(x),y),
\]
where \(V_t\) denotes labeled source validation/calibration samples from domain
\(t\). For cross-entropy experiments, the same definition is used with
cross-entropy loss. In contrast, final reported accuracy and cross-entropy are
standard unweighted metrics computed over the held-out target samples.

We evaluate the proposed convex formulations by sweeping their prespecified
hyperparameter grids and reporting the best feasible result for each target
setting. 
When both global-weight and local-responsibility prediction heads are available,
both heads are applied to the same target tensor after optimization. Reported
best-over-grid results are diagnostic and are not used as a source-free
deployment selection rule.
This reporting protocol is applied uniformly to all
proposed convex solvers. The optimization problems are implemented in CVXPY and
solved with SCS in the reported runs. 
The smoothing and regularization parameters \(\eta\) and \(\beta\) are external
hyperparameters rather than optimization variables. For the
\(\eta,\beta\)-regularized solvers, we sweep
\(\eta,\beta\in\{10^{-3},10^{-1},1\}\), using SCS as the CVXPY backend; within
each solver call, these values are fixed. Principled source-free selection of
these parameters is left for future work.

The reported solver numbers should therefore be interpreted as diagnostic
best-over-grid performance over a fixed hyperparameter grid. They quantify the
potential of each convex formulation under the prescribed grid, rather than a separate hyperparameter-selection procedure. The same target tensors and
evaluation metrics are used for all aggregation methods within each experiment, so the comparison isolates the effect of the aggregation rule given the fixed source experts and source-evidence estimates.

For Office-31 and Office-Home, we repeat the full experimental pipeline over five
seeds. These seeds affect the random components of the pipeline, including
source-expert training, train/test splitting where applicable, and target-mixture
sampling. The reported means and standard deviations for the deterministic convex
methods are computed across these five seeded experimental pipelines. Conditional on fixed \(\Psi\), \(P\), solver backend, and hyperparameter setting,
the proposed convex solvers are deterministic.

For DomainNet, we use the official train/test splits released with the benchmark
and do not create additional random splits. Consequently, repeated runs of the same
convex solver with different random seeds do not represent meaningful experimental
variability, and deterministic scores are reported for the proposed methods. In
contrast, the DC baseline is non-convex and initialization-dependent, so it is
repeated over multiple random initializations and reported with the corresponding
variability.

\paragraph{Baselines.}
All baselines use the same fixed source-expert predictions \(\Psi\),
source-evidence matrix \(P\), target mixtures, and evaluation metrics as the
proposed solvers. Held-out labels are used only to compute the reported metrics
and non-feasible diagnostic references. We use the baseline definitions from
the main paper's Experiments section, with the DC implementation following
Zalman and Fine~\cite{zalman2023renyi_msa}.

\subsection{Additional Source-Pool Results}
\label{app:additional_source_pool_results}

Throughout the tables below, \emph{Any-Expert Acc.} denotes the fraction of
target samples for which at least one frozen source expert predicts the true
label; it is a non-feasible diagnostic upper reference, not an implementable
aggregation method.

In addition to the all-source setting reported in the main text, we evaluate a
stricter \emph{target-sources-only} setting, where the candidate source pool is
restricted to the domains composing the synthetic target mixture. This removes
experts outside the target construction and tests whether the convex formulations
remain effective when the available expert pool is smaller and exactly aligned
with the target support.

Tables~\ref{tab:office31_original_target_sources_only_5seeds},
\ref{tab:office31_uniform_target_sources_only_5seeds},
\ref{tab:officehome_original_target_sources_only}, and
\ref{tab:officehome_uniform_target_sources_only}
report these results. The proposed convex formulations preserve the main trends
from the all-source experiments and remain competitive with the Oracle and
Uniform references.

Together, these results indicate that the gains in the all-source setting are not
solely due to additional non-target experts: restricting the candidate pool to the
target-mixture support preserves the qualitative trends.

\subsection{DomainNet Results}
\label{app:domainnet_results}

DomainNet~\cite{peng2019m3sda} provides a larger and more heterogeneous benchmark with
six source domains and 345 classes. Because the full set of target mixtures is
large, we report all evaluated DomainNet target subsets, from pairs to the
six-domain mixture. 
The construction follows the Office experiments: source experts are fixed,
target sets are formed from held-out benchmark test samples according to
prescribed mixture weights, and aggregation methods operate on the resulting
\(\Psi,P\) tensors. Labels are used only for final evaluation.

Tables~\ref{tab:domainnet_non_uniform_part1}--\ref{tab:domainnet_non_uniform_part3}
and Tables~\ref{tab:domainnet_uniform_part1}--\ref{tab:domainnet_uniform_part3}
report DomainNet results under non-uniform and uniform target-mixture strategies,
respectively. These experiments use the all-source setting, so all six source
experts are included in the candidate pool.

The DomainNet results confirm the qualitative trends observed on Office-31 and
Office-Home at larger scale: the convex formulations consistently improve over
DC and Uniform on most target subsets and remain close to the Oracle reference.
Since DomainNet uses official fixed splits, we do not report seed-based
variability for deterministic convex solvers; DC variability reflects restart
and initialization sensitivity.

\begin{table*}[t]
\centering
\small
\setlength{\tabcolsep}{3.2pt}
\begin{tabular}{lcccccccc}
\toprule
\multirow{2}{*}{\textbf{Method}}
& \multicolumn{7}{c}{\textbf{Target Domains}} 
& \multirow{2}{*}{\textbf{Mean}} \\
\cmidrule(lr){2-8}
& \textbf{A} & \textbf{W} & \textbf{D}
& \textbf{A+W} & \textbf{A+D} & \textbf{W+D} & \textbf{A+W+D} & \\
\midrule
SRC-a
& $81.78{\pm}0.73$
& $60.69{\pm}2.69$
& $60.57{\pm}1.14$
& $74.19{\pm}1.56$
& $77.08{\pm}0.75$
& $61.53{\pm}2.06$
& $72.22{\pm}1.63$
& $69.72$ \\
SRC-w
& $47.88{\pm}3.05$
& $93.70{\pm}1.23$
& $93.02{\pm}0.96$
& $76.93{\pm}3.69$
& $82.85{\pm}1.67$
& $94.49{\pm}1.31$
& $87.14{\pm}0.76$
& $82.29$ \\
SRC-d
& $49.09{\pm}3.20$
& $91.66{\pm}1.92$
& $95.09{\pm}0.95$
& $78.34{\pm}2.92$
& $86.26{\pm}1.98$
& $94.98{\pm}1.51$
& $89.20{\pm}1.65$
& $83.52$ \\
\midrule
Any-Expert Acc.
& $86.24{\pm}0.63$
& $98.48{\pm}0.52$
& $99.22{\pm}0.81$
& $94.51{\pm}0.42$
& $97.26{\pm}0.44$
& $99.29{\pm}0.45$
& $97.96{\pm}0.41$
& $96.14$ \\
ORACLE
& $81.78{\pm}0.73$
& $93.70{\pm}1.23$
& $95.09{\pm}0.95$
& $90.80{\pm}0.84$
& $92.95{\pm}0.72$
& $95.66{\pm}1.09$
& $94.80{\pm}0.59$
& $92.11$ \\
\midrule
UNIFORM
& $81.78{\pm}0.73$
& $94.15{\pm}0.75$
& $94.24{\pm}1.11$
& $90.92{\pm}0.92$
& $93.91{\pm}0.20$
& $95.41{\pm}0.93$
& $94.80{\pm}0.59$
& $92.17$ \\
DC
& $81.55{\pm}1.03$
& $93.04{\pm}2.11$
& $94.52{\pm}1.35$
& $90.59{\pm}1.03$
& $94.11{\pm}0.26$
& $95.42{\pm}1.29$
& $94.80{\pm}0.77$
& $92.00$ \\
\midrule
XI-FORM
& $\mathbf{82.25{\pm}0.70}$
& $95.95{\pm}0.53$
& $\mathbf{96.66{\pm}1.54}$
& $91.52{\pm}0.94$
& $\mathbf{95.09{\pm}0.64}$
& $96.16{\pm}1.35$
& $\mathbf{94.95{\pm}0.75}$
& $93.23$ \\
XI-FORM-A
& $82.24{\pm}0.76$
& $95.70{\pm}1.14$
& $96.65{\pm}1.41$
& $\mathbf{91.56{\pm}0.93}$
& $95.02{\pm}0.63$
& $96.19{\pm}1.63$
& $\mathbf{94.95{\pm}0.75}$
& $93.19$ \\
XI-FORM-B
& $82.11{\pm}0.85$
& $\mathbf{97.15{\pm}0.80}$
& $95.88{\pm}0.72$
& $91.26{\pm}1.15$
& $94.48{\pm}0.69$
& $\mathbf{98.00{\pm}0.55}$
& $\mathbf{94.95{\pm}0.77}$
& $\mathbf{93.25}$ \\

\bottomrule
\end{tabular}

\caption{Office-31 classification accuracy with \(0\)-\(1\)-loss constraints under uniform target settings in the all-source setting. All available source experts are included in the candidate pool. The Mean column averages the target-wise mean accuracies.}
\label{tab:office31_uniform_all_5seeds}

\end{table*}

\begin{table*}[t]
\centering
\small
\setlength{\tabcolsep}{5.0pt}
\begin{tabular}{lccccc}
\toprule
\multirow{2}{*}{\textbf{Method}}
& \multicolumn{4}{c}{\textbf{Target Domains}}
& \multirow{2}{*}{\textbf{Mean}} \\
\cmidrule(lr){2-5}
& \textbf{A+W} & \textbf{A+D} & \textbf{W+D} & \textbf{A+W+D} & \\
\midrule
\textbf{Target Weights}
& $(0.75,0.25)$
& $(0.2,0.8)$
& $(0.3,0.7)$
& $(0.15,0.65,0.2)$
& -- \\
\midrule
SRC-a
& $79.29{\pm}0.58$
& $67.31{\pm}1.27$
& --
& $69.25{\pm}1.30$
& $71.95$ \\
SRC-w
& $63.23{\pm}1.22$
& --
& $94.10{\pm}1.14$
& $87.53{\pm}1.86$
& $81.62$ \\
SRC-d
& --
& $92.40{\pm}2.44$
& $92.79{\pm}1.64$
& $93.58{\pm}1.62$
& $92.93$ \\
\midrule
Any-Expert Acc.
& $90.31{\pm}0.60$
& $97.54{\pm}0.25$
& $98.28{\pm}0.50$
& $98.79{\pm}0.26$
& $96.23$ \\
ORACLE
& $87.48{\pm}0.53$
& $94.57{\pm}0.97$
& $94.83{\pm}0.98$
& $95.72{\pm}1.08$
& $93.15$ \\
\midrule
UNIFORM
& $87.64{\pm}0.49$
& $93.66{\pm}0.89$
& $94.97{\pm}0.89$
& $95.44{\pm}0.94$
& $92.93$ \\
DC
& $87.66{\pm}0.51$
& $\mathbf{94.96{\pm}1.05}$
& $94.88{\pm}0.87$
& $95.48{\pm}1.90$
& $93.24$ \\
\midrule
XI-FORM
& $\mathbf{87.95{\pm}0.24}$
& $94.17{\pm}1.08$
& $\mathbf{95.95{\pm}0.74}$
& $95.49{\pm}0.99$
& $93.39$ \\
XI-FORM-A
& $87.87{\pm}0.17$
& $94.11{\pm}1.00$
& $95.90{\pm}0.82$
& $\mathbf{95.82{\pm}1.03}$
& $\mathbf{93.43}$ \\
XI-FORM-B & $87.54{\pm}0.63$ & $92.97{\pm}1.49$ & $96.12{\pm}0.52$ & $95.40{\pm}0.85$ & $93.01$ \\
\bottomrule
\end{tabular}

\caption{Office-31 classification accuracy with \(0\)-\(1\)-loss constraints under non-uniform target mixtures in the target-source setting. The candidate source pool contains only the domains composing each target mixture. Target weights are reported in the order shown in the corresponding target-domain column. The Mean column averages the target-wise mean accuracies.}
\label{tab:office31_original_target_sources_only_5seeds}

\end{table*}

\begin{table*}[t]
\centering
\small
\setlength{\tabcolsep}{5.0pt}
\begin{tabular}{lccccc}
\toprule
\multirow{2}{*}{\textbf{Method}}
& \multicolumn{4}{c}{\textbf{Target Domains}}
& \multirow{2}{*}{\textbf{Mean}} \\
\cmidrule(lr){2-5}
& \textbf{A+W} & \textbf{A+D} & \textbf{W+D} & \textbf{A+W+D} & \\
\midrule
SRC-a
& $74.52{\pm}1.29$
& $76.94{\pm}0.86$
& --
& $71.79{\pm}1.55$
& $74.42$ \\
SRC-w
& $78.53{\pm}1.56$
& --
& $94.59{\pm}1.40$
& $87.45{\pm}0.80$
& $86.86$ \\
SRC-d
& --
& $86.44{\pm}2.19$
& $95.26{\pm}1.61$
& $89.42{\pm}1.89$
& $90.37$ \\
\midrule
Any-Expert Acc.
& $93.27{\pm}1.04$
& $96.16{\pm}0.72$
& $98.79{\pm}0.23$
& $97.86{\pm}0.25$
& $96.52$ \\
\midrule
UNIFORM
& $91.21{\pm}0.69$
& $93.38{\pm}0.70$
& $96.01{\pm}1.31$
& $94.90{\pm}0.69$
& $93.88$ \\
DC
& $91.06{\pm}0.97$
& $\mathbf{93.79{\pm}0.42}$
& $96.00{\pm}1.32$
& $95.01{\pm}0.94$
& $93.97$ \\
\midrule
XI-FORM
& $\mathbf{91.38{\pm}0.71}$
& $93.59{\pm}0.97$
& $96.34{\pm}1.16$
& $94.90{\pm}0.69$
& $\mathbf{94.05}$ \\
XI-FORM-A
& $91.37{\pm}0.69$
& $93.56{\pm}0.91$
& $96.34{\pm}1.33$
& $94.90{\pm}0.69$
& $94.04$ \\
XI-FORM-B
& $90.87{\pm}0.85$
& $92.95{\pm}0.74$
& $\mathbf{96.90{\pm}1.18}$
& $\mathbf{95.18{\pm}0.83}$
& $93.98$ \\
\bottomrule
\end{tabular}

\caption{Office-31 classification accuracy with \(0\)-\(1\)-loss constraints under uniform target mixtures in the target-source setting. The candidate source pool contains only the domains composing each target mixture; hence Oracle coincides with UNIFORM and is omitted.}
\label{tab:office31_uniform_target_sources_only_5seeds}

\end{table*}

\begin{table*}[t]
\centering
\small
\setlength{\tabcolsep}{3.0pt}
\begin{tabular}{lcccccc}
\toprule
\multirow{2}{*}{\textbf{Method}}
& \multicolumn{6}{c}{\textbf{Target Domains (Pairs)}} \\
\cmidrule(lr){2-7}
& \textbf{A+C} & \textbf{A+P} & \textbf{A+R} & \textbf{C+P} & \textbf{C+R} & \textbf{P+R} \\
\midrule
\textbf{Target Weights}
& $(0.8,0.2,0,0)$
& $(0.25,0,0.75,0)$
& $(0.7,0,0,0.3)$
& $(0,0.15,0.85,0)$
& $(0,0.35,0,0.65)$
& $(0,0,0.8,0.2)$ \\
\midrule
SRC-Art
& $82.34{\pm}0.9$ & $65.64{\pm}1.5$ & $86.29{\pm}0.7$ & $51.97{\pm}2.3$ & $55.13{\pm}3.6$ & $58.80{\pm}3.4$ \\
SRC-Clipart
& $55.51{\pm}1.1$ & $53.12{\pm}1.8$ & $51.65{\pm}1.9$ & $62.00{\pm}0.9$ & $72.82{\pm}0.3$ & $57.51{\pm}1.0$ \\
SRC-Product
& $41.58{\pm}1.2$ & $84.46{\pm}0.4$ & $50.33{\pm}1.3$ & $88.89{\pm}0.4$ & $55.60{\pm}4.4$ & $91.94{\pm}0.4$ \\
SRC-RW
& $56.31{\pm}1.4$ & $70.33{\pm}1.1$ & $70.33{\pm}1.1$ & $69.24{\pm}1.6$ & $77.85{\pm}0.6$ & $78.89{\pm}0.9$ \\
\midrule
Any-Expert Acc.
& $96.53{\pm}0.9$ & $98.26{\pm}0.3$ & $97.41{\pm}1.0$ & $98.41{\pm}0.2$ & $97.52{\pm}0.4$ & $98.78{\pm}0.1$ \\
ORACLE
& $93.70{\pm}1.3$ & $96.09{\pm}0.5$ & $93.22{\pm}1.2$ & $97.27{\pm}0.3$ & $95.47{\pm}0.3$ & $96.92{\pm}0.6$ \\

\midrule
UNIFORM
& $92.40{\pm}1.5$ & $95.83{\pm}0.5$ & $92.51{\pm}1.3$ & $96.43{\pm}0.4$ & $\mathbf{95.38{\pm}0.3}$ & $\mathbf{96.11{\pm}0.3}$ \\
DC
& $91.91{\pm}1.0$ & $87.42{\pm}5.1$ & $88.94{\pm}1.6$ & $90.33{\pm}4.9$ & $92.11{\pm}1.6$ & $94.78{\pm}0.7$ \\
\midrule
XI-FORM
& $92.12{\pm}1.3$ & $96.19{\pm}0.1$ & $\mathbf{93.62{\pm}1.3}$ & $\mathbf{97.63{\pm}0.1}$ & $95.31{\pm}0.4$ & $94.78{\pm}1.4$ \\
XI-FORM-A
& $91.64{\pm}0.1$ & $96.42{\pm}0.0$ & $93.41{\pm}1.1$ & $97.28{\pm}0.2$ & $95.05{\pm}0.4$ & $94.76{\pm}0.9$ \\
XI-FORM-B
& $\mathbf{92.99{\pm}1.5}$ & $\mathbf{96.47{\pm}0.6}$ & $93.07{\pm}1.5$ & $96.39{\pm}0.8$ & $94.04{\pm}0.7$ & $95.25{\pm}0.5$ \\
\bottomrule
\end{tabular}

\vspace{0.9em}

\begin{tabular}{lcccccc}
\toprule
\multirow{2}{*}{\textbf{Method}}
& \multicolumn{5}{c}{\textbf{Target Domains (Triplets and All)}}
& \multirow{2}{*}{\textbf{Mean}} \\
\cmidrule(lr){2-6}
& \textbf{A+C+P} & \textbf{A+C+R} & \textbf{A+P+R} & \textbf{C+P+R} & \textbf{A+C+P+R} & \\
\midrule
\textbf{Target Weights}
& $(0.5,0.1,0.4,0)$
& $(0.15,0.7,0,0.15)$
& $(0.6,0,0.2,0.2)$
& $(0,0.1,0.3,0.6)$
& $(0.4,0.1,0.1,0.4)$
& -- \\
\midrule
SRC-Art
& $75.80{\pm}4.5$ & $51.01{\pm}1.5$ & $81.30{\pm}0.1$ & $59.41{\pm}3.4$ & $73.70{\pm}1.3$ & $67.40$ \\
SRC-Clipart
& $54.40{\pm}3.2$ & $83.00{\pm}1.1$ & $50.25{\pm}1.9$ & $61.10{\pm}3.1$ & $57.40{\pm}1.1$ & $59.89$ \\
SRC-Product
& $63.80{\pm}0.2$ & $42.38{\pm}3.1$ & $58.50{\pm}0.4$ & $74.10{\pm}1.9$ & $57.60{\pm}1.5$ & $64.47$ \\
SRC-RW
& $63.54{\pm}0.3$ & $53.10{\pm}1.9$ & $70.20{\pm}0.7$ & $84.40{\pm}1.3$ & $74.10{\pm}0.9$ & $69.84$ \\
\midrule
Any-Expert Acc.
& $97.64{\pm}0.3$ & $97.35{\pm}0.5$ & $97.94{\pm}0.4$ & $98.35{\pm}0.1$ & $97.51{\pm}0.4$ & $97.79$ \\
ORACLE
& $92.89{\pm}1.0$ & $93.42{\pm}0.6$ & $93.21{\pm}1.0$ & $94.69{\pm}0.6$ & $92.67{\pm}0.7$ & $94.50$ \\

\midrule
UNIFORM
& $\mathbf{92.58{\pm}1.1}$ & $94.01{\pm}0.2$ & $92.97{\pm}1.1$ & $\mathbf{95.66{\pm}0.2}$ & $92.75{\pm}0.4$ & $94.24$ \\
DC
& $91.58{\pm}1.3$ & $92.98{\pm}0.6$ & $90.57{\pm}1.5$ & $91.04{\pm}1.2$ & $90.63{\pm}1.0$ & $91.12$ \\
\midrule
XI-FORM
& $92.48{\pm}0.0$ & $\mathbf{94.22{\pm}0.0}$ & $93.21{\pm}0.4$ & $95.13{\pm}0.6$ & $92.90{\pm}0.7$ & $\mathbf{94.33}$ \\
XI-FORM-A
& $91.97{\pm}0.1$ & $90.01{\pm}6.6$ & $93.35{\pm}0.1$ & $95.18{\pm}0.6$ & $\mathbf{93.16{\pm}0.3}$ & $93.84$ \\
XI-FORM-B
& $92.43{\pm}0.3$ & $93.72{\pm}0.5$ & $\mathbf{93.95{\pm}1.4}$ & $93.77{\pm}0.7$ & $93.13{\pm}0.8$ & $94.11$ \\
\bottomrule
\end{tabular}

\caption{Office-Home classification accuracy with \(0\)-\(1\)-loss constraints under non-uniform target mixtures in the all-source setting. Target weights are reported in the order \((A,C,P,R)\), corresponding to Art, Clipart, Product, and Real World; all available source experts are included in the candidate pool. The Mean column averages the target-wise mean accuracies across all target domains.}
\label{tab:officehome_original_all_sources}

\end{table*}

\begin{table*}[t]
\centering
\small
\setlength{\tabcolsep}{3pt}
\begin{tabular}{lcccc}
\toprule
\multirow{2}{*}{\textbf{Method}}
& \multicolumn{4}{c}{\textbf{Target Domain}} \\
\cmidrule(lr){2-5}
& \textbf{A} & \textbf{C} & \textbf{P} & \textbf{R} \\
\midrule
SRC-A     & $94.19{\pm}1.3$ & $39.86{\pm}0.6$ & $56.78{\pm}2.2$ & $66.97{\pm}1.3$ \\
SRC-C & $45.27{\pm}1.3$ & $95.56{\pm}0.7$ & $55.94{\pm}1.2$ & $60.55{\pm}0.3$ \\
SRC-P & $43.26{\pm}1.1$ & $38.66{\pm}1.0$ & $98.03{\pm}0.2$ & $67.14{\pm}0.9$ \\
SRC-R      & $58.80{\pm}2.2$ & $43.55{\pm}2.0$ & $75.20{\pm}0.5$ & $96.87{\pm}0.5$ \\
\midrule
Any-Expert & $96.66{\pm}1.0$ & $97.22{\pm}0.3$ & $98.82{\pm}0.2$ & $98.62{\pm}0.5$ \\
ORACLE & $94.19{\pm}1.3$ & $95.56{\pm}0.7$ & $98.03{\pm}0.2$ & $96.87{\pm}0.5$ \\
\midrule
UNIFORM     & $91.72{\pm}1.9$ & $94.10{\pm}0.2$ & $94.82{\pm}0.6$ & $94.55{\pm}0.3$ \\
DC          & $93.67{\pm}2.2$ & $92.97{\pm}2.6$ & $95.02{\pm}2.4$ & $88.18{\pm}2.6$ \\
\midrule
XI-FORM           & $94.29{\pm}1.1$ & $95.36{\pm}1.0$ & $98.17{\pm}0.2$ & $\mathbf{97.05{\pm}0.5}$ \\
XI-FORM-A          & $\mathbf{94.39{\pm}1.2}$ & $95.42{\pm}0.9$ & $\mathbf{98.20{\pm}0.1}$ & $96.99{\pm}0.6$ \\
XI-FORM-B         & $94.11{\pm}1.6$ & $\mathbf{95.85{\pm}0.7}$ & $97.52{\pm}1.4$ & $96.86{\pm}1$ \\
\bottomrule
\end{tabular}

\caption{Office-Home classification accuracy with \(0\)-\(1\)-loss constraints under uniform target mixtures in the all-source setting, single-domain targets. All source experts are candidates. For single-domain targets, Oracle coincides with the matching source expert.}
\label{tab:officehome_uniform_single}

\end{table*}

\begin{table*}[t]
\centering
\small
\setlength{\tabcolsep}{3.0pt}
\begin{tabular}{lcccccc}
\toprule
\multirow{2}{*}{\textbf{Method}}
& \multicolumn{6}{c}{\textbf{Target Domains (Pairs)}} \\
\cmidrule(lr){2-7}
& \textbf{A+C} & \textbf{A+P} & \textbf{A+R} & \textbf{C+P} & \textbf{C+R} & \textbf{P+R} \\
\midrule
\textbf{Target Weights}
& $(0.8,0.2)$
& $(0.25,0.75)$
& $(0.7,0.3)$
& $(0.15,0.85)$
& $(0.35,0.65)$
& $(0.8,0.2)$ \\
\midrule
SRC-Art
& $82.44{\pm}0.88$ & $65.64{\pm}1.48$ & $86.29{\pm}0.70$ & -- & -- & -- \\
SRC-Clipart
& $55.51{\pm}1.13$ & -- & -- & $62.00{\pm}0.94$ & $72.82{\pm}0.30$ & -- \\
SRC-Product
& -- & $84.46{\pm}0.35$ & -- & $88.89{\pm}0.41$ & -- & $91.94{\pm}0.40$ \\
SRC-RW
& -- & -- & $70.33{\pm}1.14$ & -- & $77.85{\pm}0.60$ & $78.89{\pm}0.93$ \\
\midrule
Any-Expert Acc.
& $96.06{\pm}1.01$ & $97.63{\pm}0.43$ & $97.28{\pm}0.13$ & $98.15{\pm}0.21$ & $97.21{\pm}0.20$ & $98.41{\pm}0.08$ \\
ORACLE
& $93.70{\pm}1.34$ & $96.09{\pm}0.46$ & $93.22{\pm}1.22$ & $97.27{\pm}0.31$ & $95.47{\pm}0.27$ & $96.92{\pm}0.58$ \\

\midrule
UNIFORM
& $92.40{\pm}1.54$ & $95.83{\pm}0.50$ & $92.51{\pm}1.32$ & $96.43{\pm}0.35$ & $95.38{\pm}0.31$ & $96.11{\pm}0.30$ \\
DC
& $91.91{\pm}1.01$ & $87.42{\pm}5.10$ & $88.94{\pm}1.56$ & $90.33{\pm}4.90$ & $92.11{\pm}1.63$ & $94.78{\pm}0.71$ \\
\midrule
XI-FORM
& $92.40{\pm}1.54$ & $\mathbf{96.17{\pm}0.14}$ & $93.13{\pm}1.34$ & $\mathbf{97.29{\pm}0.23}$ & $95.82{\pm}0.33$ & $97.30{\pm}0.40$ \\
XI-FORM-A
& $\mathbf{93.30{\pm}1.63}$ & $\mathbf{96.17{\pm}0.14}$ & $\mathbf{93.23{\pm}1.22}$ & $97.28{\pm}0.04$ & $\mathbf{95.87{\pm}0.28}$ & $97.14{\pm}0.39$ \\
XI-FORM-B
& $92.90{\pm}2.05$ & $96.13{\pm}0.05$ & $92.86{\pm}1.69$ & $97.25{\pm}0.16$ & $95.64{\pm}0.43$ & $\mathbf{97.46{\pm}0.17}$ \\
\bottomrule
\end{tabular}

\vspace{0.9em}

\begin{tabular}{lcccccc}
\toprule
\multirow{2}{*}{\textbf{Method}}
& \multicolumn{5}{c}{\textbf{Target Domains (Triplets and All)}}
& \multirow{2}{*}{\textbf{Mean}} \\
\cmidrule(lr){2-6}
& \textbf{A+C+P} & \textbf{A+C+R} & \textbf{A+P+R} & \textbf{C+P+R} & \textbf{A+C+P+R} & \\
\midrule
\textbf{Target Weights}
& $(0.5,0.1,0.4)$
& $(0.15,0.7,0.15)$
& $(0.6,0.2,0.2)$
& $(0.1,0.3,0.6)$
& $(0.4,0.10,0.1,0.4)$
& -- \\
\midrule
SRC-Art
& $73.22{\pm}0.88$ & $51.58{\pm}0.78$ & $80.43{\pm}2.37$ & -- & $73.70{\pm}1.3$ & $73.33$ \\
SRC-Clipart
& $54.48{\pm}1.13$ & $83.09{\pm}0.74$ & -- & $62.72{\pm}0.30$ & $57.40{\pm}1.1$ & $64.00$ \\
SRC-Product
& $63.75{\pm}1.45$ & -- & $58.33{\pm}1.45$ & $72.36{\pm}0.41$ & $57.60{\pm}1.5$ & $73.90$ \\
SRC-RW
& -- & $53.66{\pm}1.25$ & $71.11{\pm}2.05$ & $83.53{\pm}1.25$ & $74.10{\pm}0.9$ & $72.78$ \\
\midrule
Any-Expert Acc.
& $97.60{\pm}0.04$ & $97.08{\pm}0.33$ & $97.94{\pm}0.38$ & $98.30{\pm}0.31$ & $97.57{\pm}0.31$ & $97.57$ \\
ORACLE
& $92.89{\pm}0.98$ & $93.92{\pm}0.62$ & $93.28{\pm}0.98$ & $94.83{\pm}0.31$ & $92.67{\pm}0.71$ & $94.57$ \\

\midrule
UNIFORM
& $92.58{\pm}1.08$ & $93.98{\pm}0.21$ & $92.97{\pm}1.08$ & $95.66{\pm}0.24$ & $92.75{\pm}0.40$ & $94.24$ \\
DC
& $91.58{\pm}1.26$ & $91.50{\pm}0.26$ & $90.57{\pm}1.45$ & $91.76{\pm}0.14$ & $90.63{\pm}1.00$ & $91.05$ \\
\midrule
XI-FORM
& $92.38{\pm}0.35$ & $94.13{\pm}0.13$ & $93.75{\pm}0.52$ & $95.93{\pm}0.33$ & $92.90{\pm}0.70$ & $94.65$ \\
XI-FORM-A
& $\mathbf{92.69{\pm}0.41}$ & $\mathbf{94.16{\pm}0.16}$ & $\mathbf{94.11{\pm}0.58}$ & $\mathbf{96.00{\pm}0.28}$ & $\mathbf{93.16{\pm}0.30}$ & $\mathbf{94.83}$ \\
XI-FORM-B
& $92.38{\pm}0.00$ & $94.04{\pm}0.12$ & $93.28{\pm}0.64$ & $95.76{\pm}0.35$ & $92.92{\pm}0.94$ & $94.60$ \\
\bottomrule
\end{tabular}

\caption{Office-Home classification accuracy with \(0\)-\(1\)-loss constraints under non-uniform target mixtures in the target-source setting. The candidate source pool contains only the domains composing each target mixture, and target weights are reported in the same order as the target-domain labels. The Mean column averages the target-wise mean accuracies across all target domains.}
\label{tab:officehome_original_target_sources_only}

\end{table*}

\begin{table*}[t]
\centering
\small
\setlength{\tabcolsep}{3.0pt}
\begin{tabular}{lcccccc}
\toprule
\multirow{2}{*}{\textbf{Method}}
& \multicolumn{6}{c}{\textbf{Target Domains (Pairs)}} \\
\cmidrule(lr){2-7}
& \textbf{A+C} & \textbf{A+P} & \textbf{A+R} & \textbf{C+P} & \textbf{C+R} & \textbf{P+R} \\
\midrule
SRC-Art
& $65.98{\pm}1.27$ & $74.88{\pm}1.44$ & $79.69{\pm}0.74$ & -- & -- & -- \\
SRC-Clipart
& $70.53{\pm}0.60$ & -- & -- & $75.72{\pm}0.61$ & $78.13{\pm}0.33$ & -- \\
SRC-Product
& -- & $70.61{\pm}0.48$ & -- & $68.27{\pm}0.62$ & -- & $82.52{\pm}0.52$ \\
SRC-RW
& -- & -- & $78.33{\pm}0.68$ & -- & $70.14{\pm}0.80$ & $85.77{\pm}0.73$ \\
\midrule
Any-Expert Acc.
& $96.32{\pm}0.76$ & $97.10{\pm}0.52$ & $97.35{\pm}0.18$ & $97.59{\pm}0.32$ & $97.16{\pm}0.16$ & $98.15{\pm}0.20$ \\
\midrule
UNIFORM
& $93.64{\pm}1.15$ & $94.62{\pm}0.91$ & $93.76{\pm}0.76$ & $95.74{\pm}0.27$ & $95.23{\pm}0.17$ & $96.03{\pm}0.35$ \\
DC
& $90.92{\pm}2.02$ & $88.80{\pm}3.12$ & $84.73{\pm}1.04$ & $91.10{\pm}2.50$ & $91.52{\pm}0.76$ & $90.39{\pm}1.63$ \\
\midrule
XI-FORM
& $93.80{\pm}1.20$ & $94.77{\pm}0.77$ & $93.82{\pm}0.82$ & $96.11{\pm}0.28$ & $95.55{\pm}0.22$ & $96.66{\pm}0.24$ \\
XI-FORM-A
& $\mathbf{94.20{\pm}1.22}$ & $95.08{\pm}0.56$ & $\mathbf{94.13{\pm}0.81}$ & $96.08{\pm}0.28$ & $\mathbf{95.61{\pm}0.23}$ & $96.63{\pm}0.23$ \\
XI-FORM-B
& $93.83{\pm}1.40$ & $\mathbf{95.35{\pm}1.50}$ & $94.09{\pm}0.54$ & $\mathbf{96.01{\pm}0.25}$ & $95.43{\pm}0.26$ & $\mathbf{96.69{\pm}0.20}$ \\
\bottomrule
\end{tabular}

\vspace{0.9em}

\begin{tabular}{lccccc}
\toprule
\multirow{2}{*}{\textbf{Method}}
& \multicolumn{4}{c}{\textbf{Target Domains (Triplets and All)}}
& \multirow{2}{*}{\textbf{Mean}} \\
\cmidrule(lr){2-5}
& \textbf{A+C+P} & \textbf{A+C+R} & \textbf{A+P+R} & \textbf{C+P+R} & \\
\midrule
SRC-Art
& $63.04{\pm}1.54$ & $67.20{\pm}2.94$ & $68.61{\pm}7.10$ & -- & $71.43$ \\
SRC-Clipart
& $66.19{\pm}0.80$ & $67.57{\pm}0.52$ & -- & $69.47{\pm}2.06$ & $71.18$ \\
SRC-Product
& $59.54{\pm}0.58$ & -- & $69.93{\pm}1.54$ & $67.14{\pm}1.55$ & $69.00$ \\
SRC-RW
& -- & $66.42{\pm}0.93$ & $75.52{\pm}4.54$ & $69.73{\pm}4.04$ & $75.99$ \\
\midrule
Any-Expert Acc.
& $97.33{\pm}0.06$ & $97.28{\pm}0.47$ & $97.66{\pm}0.43$ & $98.05{\pm}0.10$ & $97.40$ \\
\midrule
UNIFORM
& $93.99{\pm}0.74$ & $93.41{\pm}0.69$ & $94.40{\pm}0.24$ & $94.80{\pm}0.31$ & $94.56$ \\
DC
& $91.31{\pm}0.35$ & $89.84{\pm}1.04$ & $90.50{\pm}1.35$ & $90.70{\pm}0.31$ & $89.98$ \\
\midrule
XI-FORM
& $94.23{\pm}0.69$ & $94.39{\pm}0.64$ & $94.52{\pm}0.08$ & $94.94{\pm}0.53$ & $94.78$ \\
XI-FORM-A
& $\mathbf{94.47{\pm}0.72}$ & $\mathbf{94.41{\pm}0.73}$ & $\mathbf{94.53{\pm}0.21}$ & $95.14{\pm}0.50$ & $94.96$ \\
XI-FORM-B
& $94.34{\pm}1.30$ & $93.48{\pm}0.69$ & $94.31{\pm}0.66$ & $\mathbf{95.26{\pm}0.06}$ & $\mathbf{95.03}$ \\
\bottomrule
\end{tabular}

\caption{Office-Home classification accuracy with \(0\)-\(1\)-loss constraints under uniform target mixtures in the target-source setting. The candidate source pool contains only the domains composing each target mixture; hence Oracle coincides with UNIFORM and is omitted. The Mean column averages the target-wise mean accuracies across all target domains.}
\label{tab:officehome_uniform_target_sources_only}

\end{table*}

\subsection{Cross-Entropy Results}
\label{app:ce_results}

For these experiments, we report a \emph{Lower Bound} reference for
cross-entropy, analogous to the hindsight coverage reference used for \(0\)-\(1\)
loss. Let \(H\in\mathbb{R}^{n\times k\times C}\) denote the fixed source-expert
softmax predictions, where \(\Psi_{ijc}\) is the probability assigned by source
expert \(j\) to class \(c\) on sample \(x_i\). For any solver output
\(Q\), the aggregated predictor assigns the true-class probability
\[
\hat p_i(Q)
=
\sum_{j=1}^k q_{j\mid i}\Psi_{ijy_i},
\qquad q_{\cdot\mid i}\in\simplex_k .
\]
Since this is a convex combination of the true-class probabilities assigned by
the source experts,
\[
\hat p_i(Q)\le \max_{j\in[k]}\Psi_{ijy_i}.
\]
Therefore, because \(-\log(\cdot)\) is decreasing on \((0,1]\),
\[
-\log \hat p_i(Q)
\ge
-\log \!\Bigl(\max_{j\in[k]}\Psi_{ijy_i}\Bigr).
\]
Averaging over target samples gives
\[
\mathrm{CE}(Q)
=
\frac{1}{n}\sum_{i=1}^n -\log \hat p_i(Q)
\ge
\frac{1}{n}\sum_{i=1}^n
-\log\!\Bigl(\max_{j\in[k]}\Psi_{ijy_i}\Bigr).
\]

We report the right-hand side as \emph{Lower Bound}. It is a hindsight
sample-wise reference: for each sample, it selects the source expert assigning
the largest probability to the true class. This choice depends on the true label
and may vary from sample to sample, so it is not an achievable source-free
aggregation rule. It is independent of the learned solver weights and serves only
as an unattainable reference for cross-entropy.

Tables~\ref{tab:officehome_ce_original_all_sources} and
\ref{tab:officehome_ce_uniform_all_sources} report representative Office-Home
cross-entropy results under non-uniform and uniform target mixtures. The same qualitative picture emerges as in the
accuracy-based experiments: the convex formulations remain competitive with the
oracle reference and generally more stable than the DC baseline, while all
feasible methods remain above the unattainable lower-bound reference.

\begin{table*}[t]
  \centering
  \small
  \setlength{\tabcolsep}{3.0pt}
  \begin{tabular}{lcccccc}
  \toprule
  \multirow{2}{*}{\textbf{Method}}
  & \multicolumn{6}{c}{\textbf{Target Domains (Pairs)}} \\
  \cmidrule(lr){2-7}
& \textbf{A+C} & \textbf{A+P} & \textbf{A+R} & \textbf{C+P} & \textbf{C+R} & \textbf{P+R} \\
\midrule
\textbf{Target Weights}
& $(0.8,0.2,0,0)$
& $(0.25,0,0.75,0)$
& $(0.7,0,0,0.3)$
& $(0,0.15,0.85,0)$
& $(0,0.35,0,0.65)$
& $(0,0,0.8,0.2)$ \\
\midrule
SRC-Art
  & $0.76{\pm}0.07$ & $1.41{\pm}0.09$ & $0.58{\pm}0.09$ & $1.91{\pm}0.09$ & $1.74{\pm}0.07$ & $1.68{\pm}0.09$ \\
  SRC-Clipart
  & $1.86{\pm}0.05$ & $1.89{\pm}0.04$ & $2.07{\pm}0.04$ & $1.53{\pm}0.05$ & $1.12{\pm}0.04$ & $1.73{\pm}0.06$ \\
  SRC-Product
  & $2.51{\pm}0.06$ & $0.65{\pm}0.02$ & $2.07{\pm}0.07$ & $0.50{\pm}0.03$ & $1.83{\pm}0.07$ & $0.32{\pm}0.03$ \\
  SRC-RW
  & $1.85{\pm}0.08$ & $1.15{\pm}0.04$ & $1.22{\pm}0.06$ & $1.21{\pm}0.06$ & $0.98{\pm}0.04$ & $0.81{\pm}0.06$ \\
  \midrule
  Lower Bound
  & $0.17{\pm}0.06$ & $0.07{\pm}0.02$ & $0.15{\pm}0.06$ & $0.06{\pm}0.02$ & $0.08{\pm}0.01$ & $0.05{\pm}0.01$ \\
  ORACLE
  & $0.32{\pm}0.08$ & $0.20{\pm}0.03$ & $0.34{\pm}0.09$ & $0.14{\pm}0.02$ & $0.20{\pm}0.01$ & $0.16{\pm}0.02$ \\

  \midrule
  UNIFORM
  & $0.41{\pm}0.07$ & $0.33{\pm}0.04$ & $0.40{\pm}0.09$ & $0.30{\pm}0.02$ & $0.32{\pm}0.02$ & $0.30{\pm}0.03$ \\
  DC
  & $0.38{\pm}0.07$ & $0.40{\pm}0.14$ & $0.41{\pm}0.10$ & $0.36{\pm}0.18$ & $0.47{\pm}0.06$ & $0.41{\pm}0.17$ \\
  \midrule
  XI-FORM
  & $\mathbf{0.35{\pm}0.08}$ & $\mathbf{0.22{\pm}0.03}$ & $\mathbf{0.34{\pm}0.09}$ & $\mathbf{0.19{\pm}0.03}$ & $\mathbf{0.29{\pm}0.01}$ & $0.26{\pm}0.03$ \\
  XI-FORM-A
  & $\mathbf{0.35{\pm}0.08}$ & $0.23{\pm}0.03$ & $0.35{\pm}0.09$ & $0.23{\pm}0.02$ & $0.32{\pm}0.01$ & $\mathbf{0.25{\pm}0.04}$ \\
  XI-FORM-B
  & $\mathbf{0.35{\pm}0.08}$ & $\mathbf{0.22{\pm}0.03}$ & $0.35{\pm}0.09$ & $0.21{\pm}0.03$ & $0.32{\pm}0.03$ & $0.26{\pm}0.03$ \\
  \bottomrule
  \end{tabular}

  \vspace{0.9em}

  \begin{tabular}{lcccccc}
  \toprule
  \multirow{2}{*}{\textbf{Method}}
  & \multicolumn{5}{c}{\textbf{Target Domains (Triplets and All)}}
  & \multirow{2}{*}{\textbf{Mean}} \\
 \cmidrule(lr){2-6}
& \textbf{A+C+P} & \textbf{A+C+R} & \textbf{A+P+R} & \textbf{C+P+R} & \textbf{A+C+P+R} & \\
\midrule
\textbf{Target Weights}
& $(0.5,0.1,0.4,0)$
& $(0.15,0.7,0,0.15)$
& $(0.6,0,0.2,0.2)$
& $(0,0.1,0.3,0.6)$
& $(0.4,0.1,0.1,0.4)$
& -- \\
\midrule
SRC-Art
  & $1.10{\pm}0.06$ & $2.02{\pm}0.06$ & $0.76{\pm}0.06$ & $1.57{\pm}0.07$ & $1.06{\pm}0.07$ & $1.25$ \\
  SRC-Clipart
  & $1.85{\pm}0.06$ & $0.70{\pm}0.03$ & $2.03{\pm}0.04$ & $1.51{\pm}0.07$ & $1.75{\pm}0.06$ & $1.64$ \\
  SRC-Product
  & $1.53{\pm}0.02$ & $2.49{\pm}0.07$ & $1.72{\pm}0.05$ & $1.08{\pm}0.05$ & $1.78{\pm}0.06$ & $1.50$ \\
  SRC-RW
  & $1.48{\pm}0.04$ & $2.03{\pm}0.10$ & $1.23{\pm}0.05$ & $0.62{\pm}0.03$ & $1.07{\pm}0.04$ & $1.19$ \\
  \midrule
  Lower Bound
  & $0.12{\pm}0.04$ & $0.12{\pm}0.02$ & $0.13{\pm}0.05$ & $0.06{\pm}0.01$ & $0.11{\pm}0.03$ & $0.10$ \\
  ORACLE
  & $0.32{\pm}0.06$ & $0.27{\pm}0.02$ & $0.35{\pm}0.07$ & $0.23{\pm}0.02$ & $0.36{\pm}0.05$ & $0.26$ \\
  \midrule
  UNIFORM
  & $0.37{\pm}0.06$ & $0.33{\pm}0.02$ & $0.39{\pm}0.07$ & $\mathbf{0.32{\pm}0.02}$ & $\mathbf{0.37{\pm}0.05}$ & $0.35$ \\
  DC
  & $0.43{\pm}0.12$ & $0.39{\pm}0.06$ & $0.42{\pm}0.08$ & $0.47{\pm}0.06$ & $0.45{\pm}0.06$ & $0.42$ \\
  \midrule
  XI-FORM
  & $0.32{\pm}0.08$ & $0.33{\pm}0.03$ & $\mathbf{0.33{\pm}0.04}$ & $0.36{\pm}0.00$ & $0.39{\pm}0.06$ & $\mathbf{0.31}$ \\
  XI-FORM-A

  & $0.32{\pm}0.08$ & $\mathbf{0.32{\pm}0.03}$ & $\mathbf{0.33{\pm}0.04}$ & $0.34{\pm}0.00$ & $0.38{\pm}0.06$ & $0.31$ \\
  XI-FORM-B
  & $\mathbf{0.31{\pm}0.05}$ & $\mathbf{0.32{\pm}0.03}$ & $0.34{\pm}0.04$ & $0.35{\pm}0.03$ & $\mathbf{0.37{\pm}0.05}$ & $0.31$ \\
  \bottomrule
  \end{tabular}

  \caption{Office-Home cross-entropy with cross-entropy-loss constraints under non-uniform target mixtures in the all-source setting. Target weights are reported in the order \((A,C,P,R)\), corresponding to Art, Clipart, Product, and Real World; all available source experts are included in the candidate pool. Lower values are better. The Mean column averages the target-wise mean cross-entropy across all target domains.}
  \label{tab:officehome_ce_original_all_sources}

\end{table*}

\begin{table*}[t]
  \centering
  \small
  \setlength{\tabcolsep}{3.0pt}
  \begin{tabular}{lcccccc}
  \toprule
  \multirow{2}{*}{\textbf{Method}}
  & \multicolumn{6}{c}{\textbf{Target Domains (Pairs)}} \\
  \cmidrule(lr){2-7}
  & \textbf{A+C} & \textbf{A+P} & \textbf{A+R} & \textbf{C+P} & \textbf{C+R} & \textbf{P+R} \\
  \midrule
  SRC-Art
  & $1.42{\pm}0.08$ & $1.03{\pm}0.08$ & $0.79{\pm}0.09$ & $2.17{\pm}0.08$ & $1.94{\pm}0.06$ & $1.54{\pm}0.09$ \\
  SRC-Clipart
  & $1.23{\pm}0.03$ & $2.01{\pm}0.06$ & $1.95{\pm}0.05$ & $0.98{\pm}0.03$ & $0.91{\pm}0.03$ & $1.70{\pm}0.06$ \\
  SRC-Product
  & $2.63{\pm}0.07$ & $1.24{\pm}0.02$ & $1.84{\pm}0.06$ & $1.43{\pm}0.03$ & $2.03{\pm}0.05$ & $0.68{\pm}0.03$ \\
  SRC-RW
  & $2.10{\pm}0.07$ & $1.32{\pm}0.04$ & $0.90{\pm}0.03$ & $1.74{\pm}0.07$ & $1.32{\pm}0.06$ & $0.56{\pm}0.03$ \\
  \midrule
  Lower Bound
  & $0.14{\pm}0.04$ & $0.11{\pm}0.04$ & $0.12{\pm}0.04$ & $0.08{\pm}0.01$ & $0.09{\pm}0.01$ & $0.05{\pm}0.01$ \\
  ORACLE
  & $0.30{\pm}0.06$ & $0.27{\pm}0.05$ & $0.32{\pm}0.06$ & $0.20{\pm}0.02$ & $0.21{\pm}0.01$ & $0.19{\pm}0.02$ \\
  \midrule
  UNIFORM
  & $0.37{\pm}0.05$ & $0.37{\pm}0.06$ & $0.38{\pm}0.06$ & $0.31{\pm}0.02$ & $0.33{\pm}0.01$ & $0.31{\pm}0.02$ \\
  
  DC
  & $0.37{\pm}0.08$ & $0.41{\pm}0.13$ & $0.45{\pm}0.04$ & $0.39{\pm}0.13$ & $0.44{\pm}0.12$ & $0.47{\pm}0.09$ \\
  \midrule
  XI-FORM
  & $\mathbf{0.31{\pm}0.06}$ & $\mathbf{0.27{\pm}0.05}$ & $\mathbf{0.32{\pm}0.06}$ & $\mathbf{0.21{\pm}0.02}$ & $0.40{\pm}0.21$ & $\mathbf{0.27{\pm}0.03}$ \\
  XI-FORM-A

  & $\mathbf{0.31{\pm}0.06}$ & $0.28{\pm}0.06$ & $0.33{\pm}0.06$ & $\mathbf{0.21{\pm}0.01}$ & $\mathbf{0.32{\pm}0.02}$ & $0.29{\pm}0.03$ \\
  XI-FORM-B
  & $\mathbf{0.31{\pm}0.06}$ & $0.28{\pm}0.06$ & $0.33{\pm}0.06$ & $\mathbf{0.21{\pm}0.02}$ & $\mathbf{0.32{\pm}0.01}$ & $0.29{\pm}0.02$ \\
  \bottomrule
  \end{tabular}

  \vspace{0.9em}

  \begin{tabular}{lcccccc}
  \toprule
  \multirow{2}{*}{\textbf{Method}}
  & \multicolumn{5}{c}{\textbf{Target Domains (Triplets and All)}}
  & \multirow{2}{*}{\textbf{Mean}} \\
  \cmidrule(lr){2-6}
  & \textbf{A+C+P} & \textbf{A+C+R} & \textbf{A+P+R} & \textbf{C+P+R} & \textbf{A+C+P+R} & \\
  \midrule
  SRC-Art
  & $1.54{\pm}0.08$ & $1.38{\pm}0.08$ & $1.12{\pm}0.08$ & $1.88{\pm}0.07$ & $1.48{\pm}0.08$ & $1.48$ \\
  SRC-Clipart
  & $1.40{\pm}0.04$ & $1.36{\pm}0.03$ & $1.88{\pm}0.06$ & $1.20{\pm}0.04$ & $1.46{\pm}0.04$ & $1.46$ \\
  SRC-Product
  & $1.78{\pm}0.04$ & $2.18{\pm}0.07$ & $1.26{\pm}0.04$ & $1.38{\pm}0.03$ & $1.66{\pm}0.05$ & $1.65$ \\
  SRC-RW
  & $1.72{\pm}0.05$ & $1.45{\pm}0.05$ & $0.92{\pm}0.02$ & $1.21{\pm}0.04$ & $1.32{\pm}0.04$ & $1.32$ \\
  \midrule
  Lower Bound
  & $0.11{\pm}0.03$ & $0.12{\pm}0.03$ & $0.10{\pm}0.03$ & $0.08{\pm}0.01$ & $0.10{\pm}0.03$ & $0.10$ \\
  ORACLE
  & $0.31{\pm}0.04$ & $0.33{\pm}0.04$ & $0.32{\pm}0.04$ & $0.25{\pm}0.01$ & $0.34{\pm}0.03$ & $0.28$ \\

  \midrule
  UNIFORM
  & $0.35{\pm}0.04$ & $0.36{\pm}0.04$ & $0.35{\pm}0.04$ & $0.32{\pm}0.02$ & $\mathbf{0.34{\pm}0.03}$ & $0.35$ \\
  DC
  & $0.44{\pm}0.09$ & $0.44{\pm}0.05$ & $0.47{\pm}0.09$ & $0.44{\pm}0.08$ & $0.46{\pm}0.05$ & $0.43$ \\
  \midrule
  XI-FORM
  & $0.32{\pm}0.04$ & $\mathbf{0.34{\pm}0.04}$ & $\mathbf{0.33{\pm}0.04}$ & $\mathbf{0.30{\pm}0.05}$ & $0.36{\pm}0.03$ & $\mathbf{0.31}$ \\
  XI-FORM-A

  & $0.32{\pm}0.04$ & $0.35{\pm}0.04$ & $\mathbf{0.33{\pm}0.04}$ & $0.34{\pm}0.02$ & $0.36{\pm}0.03$ & $0.31$ \\
  XI-FORM-B
  & $\mathbf{0.31{\pm}0.04}$ & $0.35{\pm}0.03$ & $\mathbf{0.33{\pm}0.04}$ & $0.34{\pm}0.02$ & $0.36{\pm}0.03$ & $\mathbf{0.31}$ \\
  \bottomrule
  \end{tabular}

  \caption{Office-Home cross-entropy with cross-entropy-loss constraints under uniform target mixtures in the all-source setting. All available source experts are included in the candidate pool. Lower values are better. The Mean column averages the target-wise mean cross-entropy across all target domains.}
  \label{tab:officehome_ce_uniform_all_sources}

\end{table*}

\subsection{Compute Resources}
\label{app:compute_resources}

All experiments were run on a Linux server with 64 logical CPU cores, approximately
251GB of system memory, and NVIDIA RTX 3090 GPUs. Neural source-expert training,
feature extraction, and construction of the \(\Psi,P\) caches use GPU acceleration. The
convex solver stage is executed on CPU through CVXPY, using SCS for the reported runs.
Numerical thread counts are limited to avoid CPU oversubscription during parallel
solver sweeps.

The dominant computational costs are source-expert training, feature extraction, and
density-matrix construction. 
Once the source experts, density estimates, target sets, and a grid setting are
specified, individual convex solver calls are substantially cheaper than the neural training and feature-construction stages, although large
hyperparameter sweeps and large DomainNet target tensors can still incur nontrivial
CPU cost.

For the Office experiments, we repeat the full seeded experimental pipeline over five
seeds. For DomainNet, we use the official predefined train/test splits and do not
resample the benchmark. The DC baseline is repeated over multiple seeds or restarts
because it is non-convex and initialization-dependent, whereas the proposed convex
solvers are deterministic conditional on the fixed tensors, solver backend, and
hyperparameters.

The full research process required additional exploratory and debugging runs beyond
the final experiments reported in the paper. These preliminary runs were used for
implementation validation, hyperparameter-range selection, numerical-stability checks,
and cache construction, and are not included in the reported experimental tables.

\paragraph{Optimization complexity.}
Let \(n\) be the number of target samples, \(k\) the number of source experts,
and \(C\) the number of classes. The global-weight head uses \(O(k)\) variables,
whereas the local-responsibility head optimizes
\(Q\in\mathbb{R}^{n\times k}\), giving \(O(nk)\) variables and \(O(nk)\)
additional memory. Retaining the full source-prediction tensor costs
\(O(nkC)\) memory. Once the fixed tensors \(\Psi\), \(P\), and the loss matrix are
computed, objective and aggregate-risk constraint evaluations are linear in the
sample--expert entries, \(O(nk)\). Since \(k\) is small in our benchmarks
(\(k=3,4,6\)), the solver stage scales linearly with the target-set size; the
\(W\)-head is the lightweight variant, while the \(Q\)-head is more expressive
but computationally heavier.

\begin{table*}[t]
\centering
\small
\setlength{\tabcolsep}{1.5pt}
\begin{tabular}{lccccccccc}
\toprule
\textbf{Method} & \textbf{C+I} & \textbf{C+P} & \textbf{C+Q} & \textbf{C+R} & \textbf{C+S} & \textbf{I+P} & \textbf{I+Q} & \textbf{I+R} & \textbf{I+S} \\
\midrule
SRC-C & $36.22$ & $62.65$ & $16.08$ & $43.51$ & $69.21$ & $29.60$ & $10.92$ & $35.03$ & $30.26$ \\
SRC-I & $30.04$ & $20.04$ & $5.18$ & $32.29$ & $20.07$ & $20.25$ & $32.17$ & $34.22$ & $22.16$ \\
SRC-P & $23.12$ & $44.91$ & $9.55$ & $46.52$ & $38.33$ & $67.85$ & $14.59$ & $38.32$ & $28.17$ \\
SRC-Q & $2.99$ & $6.40$ & $59.34$ & $3.22$ & $8.03$ & $1.58$ & $12.66$ & $2.48$ & $5.17$ \\
SRC-R & $29.81$ & $44.69$ & $9.80$ & $77.27$ & $45.91$ & $41.91$ & $16.61$ & $65.88$ & $30.41$ \\
SRC-S & $18.72$ & $35.48$ & $17.07$ & $37.47$ & $42.74$ & $26.19$ & $9.05$ & $34.26$ & $58.61$ \\
\midrule
Any-Expert Acc. & $61.34$ & $81.95$ & $74.03$ & $86.57$ & $84.45$ & $77.04$ & $52.46$ & $77.86$ & $72.77$ \\
ORACLE & $51.62$ & $69.40$ & $68.51$ & $78.25$ & $72.86$ & $67.92$ & $43.83$ & $69.37$ & $62.89$ \\
\midrule
UNIFORM & $46.37$ & $65.78$ & $58.36$ & $71.77$ & $65.38$ & $68.40$ & $39.71$ & $63.03$ & $52.49$ \\
DC & $48.10{\pm}1.51$ & $69.24{\pm}2.68$ & $59.98{\pm}1.87$ & $68.29{\pm}5.49$ & $72.16{\pm}0.78$ & $68.20{\pm}0.10$ & $39.79{\pm}1.51$ & $58.72{\pm}4.90$ & $57.41{\pm}4.25$ \\
\midrule
XI-FORM & $\mathbf{52.19}$ & $\mathbf{72.23}$ & $\mathbf{67.01}$ & $\mathbf{79.28}$ & $\mathbf{74.83}$ & $68.38$ & $\mathbf{44.49}$ & $\mathbf{70.12}$ & $\mathbf{63.03}$ \\
XI-FORM-A & $51.95$ & $68.11$ & $64.86$ & $75.81$ & $73.97$ & $68.39$ & $43.49$ & $66.94$ & $62.12$ \\
XI-FORM-B & $51.78$ & $67.44$ & $65.25$ & $78.04$ & $73.97$ & $\mathbf{68.43}$ & $43.54$ & $69.25$ & $61.93$ \\
\bottomrule
\end{tabular}

\vspace{0.7em}

\begin{tabular}{lccccccccc}
\toprule
\textbf{Method} & \textbf{P+Q} & \textbf{P+R} & \textbf{P+S} & \textbf{Q+R} & \textbf{Q+S} & \textbf{R+S} & \textbf{C+I+P} & \textbf{C+I+Q} & \textbf{C+I+R} \\
\midrule
SRC-C & $8.88$ & $37.47$ & $28.76$ & $25.76$ & $25.90$ & $37.00$ & $17.74$ & $46.36$ & $32.31$ \\
SRC-I & $5.77$ & $28.74$ & $16.78$ & $21.29$ & $14.07$ & $27.61$ & $34.69$ & $21.44$ & $35.36$ \\
SRC-P & $16.07$ & $49.78$ & $49.25$ & $26.23$ & $23.03$ & $38.96$ & $23.99$ & $25.43$ & $29.30$ \\
SRC-Q & $56.50$ & $2.88$ & $3.28$ & $32.25$ & $25.67$ & $3.95$ & $1.37$ & $16.71$ & $2.52$ \\
SRC-R & $8.72$ & $64.63$ & $34.60$ & $45.10$ & $24.02$ & $60.07$ & $21.82$ & $31.85$ & $41.27$ \\
SRC-S & $14.40$ & $38.13$ & $46.29$ & $29.95$ & $52.47$ & $53.28$ & $12.96$ & $26.51$ & $24.05$ \\
\midrule
Any-Expert Acc. & $71.98$ & $81.76$ & $76.13$ & $80.27$ & $77.45$ & $82.22$ & $54.17$ & $72.77$ & $66.84$ \\
ORACLE & $67.49$ & $70.97$ & $59.46$ & $73.95$ & $67.66$ & $72.16$ & $43.97$ & $60.29$ & $57.47$ \\
\midrule
UNIFORM & $58.65$ & $68.63$ & $60.73$ & $66.10$ & $57.59$ & $64.32$ & $42.10$ & $56.47$ & $52.28$ \\
DC & $50.36{\pm}10.60$ & $65.21{\pm}2.97$ & $63.43{\pm}1.58$ & $58.18{\pm}1.36$ & $61.26{\pm}4.02$ & $62.06{\pm}3.69$ & $41.68{\pm}1.04$ & $58.68{\pm}3.82$ & $55.52{\pm}1.27$ \\
\midrule
XI-FORM & $\mathbf{66.68}$ & $\mathbf{72.59}$ & $\mathbf{63.88}$ & $\mathbf{74.28}$ & $\mathbf{68.96}$ & $\mathbf{73.12}$ & $\mathbf{44.72}$ & $63.15$ & $56.58$ \\
XI-FORM-A & $65.97$ & $70.33$ & $61.47$ & $73.27$ & $67.80$ & $71.78$ & $43.48$ & $63.31$ & $57.41$ \\
XI-FORM-B & $65.97$ & $69.83$ & $60.68$ & $73.56$ & $67.60$ & $72.26$ & $43.30$ & $\mathbf{63.59}$ & $\mathbf{57.59}$ \\
\bottomrule
\end{tabular}

\caption{DomainNet classification accuracy under the \textbf{Non-Uniform} target-mixture strategy (all-source setting, 0-1-loss constraints). Abbreviations: C=clipart, I=infograph, P=painting, Q=quickdraw, R=real, S=sketch. For the 6-domain target the SIX\_LOW\_clipart\_real weight configuration is used. Part~I.}
\label{tab:domainnet_non_uniform_part1}

\end{table*}

\begin{table*}[t]
\centering
\small
\setlength{\tabcolsep}{1.5pt}
\begin{tabular}{lccccccccc}
\toprule
\textbf{Method} & \textbf{C+I+S} & \textbf{C+P+Q} & \textbf{C+P+R} & \textbf{C+P+S} & \textbf{C+Q+R} & \textbf{C+Q+S} & \textbf{C+R+S} & \textbf{I+P+Q} & \textbf{I+P+R} \\
\midrule
SRC-C & $25.08$ & $27.15$ & $43.18$ & $47.65$ & $28.11$ & $35.88$ & $43.60$ & $7.50$ & $18.24$ \\
SRC-I & $32.55$ & $12.02$ & $28.84$ & $18.10$ & $11.97$ & $12.45$ & $30.35$ & $4.31$ & $33.03$ \\
SRC-P & $22.45$ & $31.05$ & $46.07$ & $43.55$ & $21.85$ & $21.91$ & $43.28$ & $8.62$ & $29.58$ \\
SRC-Q & $2.36$ & $35.07$ & $3.21$ & $4.84$ & $43.34$ & $35.30$ & $3.67$ & $62.75$ & $1.03$ \\
SRC-R & $24.13$ & $20.34$ & $68.38$ & $37.98$ & $26.72$ & $22.98$ & $68.69$ & $6.18$ & $27.83$ \\
SRC-S & $27.04$ & $24.11$ & $38.97$ & $44.17$ & $24.03$ & $32.52$ & $44.28$ & $12.56$ & $14.34$ \\
\midrule
Any-Expert Acc. & $59.81$ & $75.74$ & $83.92$ & $79.56$ & $78.07$ & $79.20$ & $85.36$ & $71.64$ & $57.26$ \\
ORACLE & $49.74$ & $63.30$ & $74.20$ & $61.84$ & $69.99$ & $68.82$ & $73.90$ & $67.71$ & $47.47$ \\
\midrule
UNIFORM & $44.35$ & $62.41$ & $69.51$ & $62.61$ & $63.40$ & $61.86$ & $69.51$ & $56.95$ & $46.26$ \\
DC & $46.72{\pm}2.18$ & $62.91{\pm}2.39$ & $64.95{\pm}6.22$ & $66.46{\pm}1.86$ & $66.11{\pm}1.22$ & $67.26{\pm}1.28$ & $60.90{\pm}4.55$ & $54.57{\pm}3.34$ & $47.02{\pm}1.67$ \\
\midrule
XI-FORM & $50.53$ & $63.65$ & $73.94$ & $\mathbf{68.03}$ & $67.25$ & $68.09$ & $74.73$ & $67.73$ & $\mathbf{48.22}$ \\
XI-FORM-A & $\mathbf{50.68}$ & $\mathbf{63.87}$ & $73.13$ & $65.00$ & $\mathbf{67.62}$ & $68.47$ & $75.15$ & $67.64$ & $47.67$ \\
XI-FORM-B & $50.47$ & $62.90$ & $\mathbf{74.54}$ & $63.63$ & $67.50$ & $\mathbf{68.87}$ & $\mathbf{75.38}$ & $\mathbf{67.78}$ & $47.37$ \\
\bottomrule
\end{tabular}

\vspace{0.7em}

\begin{tabular}{lccccccccc}
\toprule
\textbf{Method} & \textbf{I+P+S} & \textbf{I+Q+R} & \textbf{I+Q+S} & \textbf{I+R+S} & \textbf{P+Q+R} & \textbf{P+Q+S} & \textbf{P+R+S} & \textbf{Q+R+S} & \textbf{C+I+P+Q} \\
\midrule
SRC-C & $23.35$ & $12.86$ & $24.21$ & $35.71$ & $30.30$ & $23.71$ & $37.16$ & $17.46$ & $25.23$ \\
SRC-I & $25.50$ & $32.49$ & $18.82$ & $33.50$ & $24.39$ & $15.64$ & $27.18$ & $15.47$ & $16.42$ \\
SRC-P & $37.08$ & $16.29$ & $23.66$ & $39.84$ & $47.09$ & $43.41$ & $42.90$ & $21.96$ & $51.06$ \\
SRC-Q & $2.95$ & $11.65$ & $18.11$ & $2.96$ & $9.41$ & $20.73$ & $3.72$ & $42.58$ & $17.87$ \\
SRC-R & $27.68$ & $20.25$ & $24.25$ & $63.70$ & $53.85$ & $27.12$ & $59.12$ & $25.36$ & $30.54$ \\
SRC-S & $36.02$ & $10.31$ & $47.04$ & $40.87$ & $32.40$ & $34.15$ & $50.34$ & $30.33$ & $25.02$ \\
\midrule
Any-Expert Acc. & $66.60$ & $54.74$ & $71.80$ & $80.04$ & $79.67$ & $77.08$ & $82.68$ & $78.13$ & $76.12$ \\
ORACLE & $50.90$ & $46.92$ & $61.72$ & $69.15$ & $66.36$ & $62.46$ & $71.54$ & $71.16$ & $64.10$ \\
\midrule
UNIFORM & $52.11$ & $42.19$ & $53.34$ & $64.92$ & $66.85$ & $63.97$ & $66.15$ & $62.84$ & $65.92$ \\
DC & $52.05{\pm}3.59$ & $44.38{\pm}0.53$ & $56.12{\pm}3.58$ & $65.45{\pm}5.18$ & $58.81{\pm}1.62$ & $63.47{\pm}3.80$ & $63.36{\pm}3.54$ & $58.20{\pm}6.83$ & $63.41{\pm}4.20$ \\
\midrule
XI-FORM & $\mathbf{54.74}$ & $\mathbf{47.36}$ & $63.09$ & $\mathbf{71.74}$ & $\mathbf{69.08}$ & $\mathbf{65.56}$ & $\mathbf{72.26}$ & $\mathbf{69.72}$ & $\mathbf{67.35}$ \\
XI-FORM-A & $53.23$ & $46.20$ & $62.83$ & $70.36$ & $68.34$ & $65.32$ & $70.43$ & $69.36$ & $67.15$ \\
XI-FORM-B & $52.86$ & $46.59$ & $\mathbf{63.14}$ & $71.54$ & $68.29$ & $64.46$ & $71.68$ & $69.67$ & $67.19$ \\
\bottomrule
\end{tabular}

\caption{DomainNet classification accuracy under the \textbf{Non-Uniform} target-mixture strategy (all-source setting, 0-1-loss constraints). Abbreviations: C=clipart, I=infograph, P=painting, Q=quickdraw, R=real, S=sketch. For the 6-domain target the SIX\_LOW\_clipart\_real weight configuration is used. Part~II.}
\label{tab:domainnet_non_uniform_part2}

\end{table*}
\begin{table*}[t]
\centering
\small
\setlength{\tabcolsep}{1.5pt}
\begin{tabular}{lccccccccc}
\toprule
\textbf{Method} & \textbf{C+I+P+R} & \textbf{C+I+P+S} & \textbf{C+I+Q+R} & \textbf{C+I+Q+S} & \textbf{C+I+R+S} & \textbf{C+P+Q+R} & \textbf{C+P+Q+S} & \textbf{C+P+R+S} & \textbf{C+Q+R+S} \\
\midrule
SRC-C & $30.61$ & $45.47$ & $27.00$ & $31.38$ & $39.65$ & $30.38$ & $24.15$ & $42.71$ & $57.32$ \\
SRC-I & $27.70$ & $21.05$ & $30.68$ & $21.21$ & $32.20$ & $18.04$ & $11.82$ & $25.99$ & $18.82$ \\
SRC-P & $50.38$ & $42.58$ & $26.21$ & $21.10$ & $36.72$ & $62.11$ & $24.31$ & $48.04$ & $34.83$ \\
SRC-Q & $2.12$ & $4.29$ & $12.81$ & $25.05$ & $3.82$ & $5.02$ & $36.82$ & $4.20$ & $12.95$ \\
SRC-R & $43.03$ & $36.04$ & $35.43$ & $22.02$ & $51.36$ & $41.07$ & $16.67$ & $48.48$ & $44.46$ \\
SRC-S & $27.39$ & $38.92$ & $22.78$ & $25.68$ & $45.11$ & $27.22$ & $32.85$ & $45.03$ & $42.40$ \\
\midrule
Any-Expert Acc. & $73.92$ & $77.28$ & $67.92$ & $71.22$ & $79.08$ & $77.69$ & $75.99$ & $83.15$ & $83.94$ \\
ORACLE & $59.20$ & $59.25$ & $57.71$ & $60.20$ & $67.73$ & $65.21$ & $65.18$ & $67.20$ & $70.58$ \\
\midrule
UNIFORM & $62.63$ & $61.04$ & $53.39$ & $55.90$ & $62.63$ & $68.46$ & $60.67$ & $67.27$ & $65.77$ \\
DC & $59.93{\pm}5.34$ & $64.36{\pm}1.16$ & $54.17{\pm}3.99$ & $54.62{\pm}5.75$ & $66.10{\pm}3.58$ & $68.40{\pm}0.26$ & $63.30{\pm}2.46$ & $69.23{\pm}1.92$ & $69.44{\pm}2.74$ \\
\midrule
XI-FORM & $63.62$ & $\mathbf{65.24}$ & $57.38$ & $\mathbf{61.93}$ & $68.43$ & $68.45$ & $63.40$ & $\mathbf{69.90}$ & $72.37$ \\
XI-FORM-A & $63.45$ & $63.69$ & $\mathbf{57.53}$ & $61.60$ & $\mathbf{68.83}$ & $68.48$ & $\mathbf{63.82}$ & $69.88$ & $72.67$ \\
XI-FORM-B & $\mathbf{63.70}$ & $63.50$ & $57.25$ & $61.89$ & $68.77$ & $\mathbf{68.60}$ & $61.65$ & $69.06$ & $\mathbf{72.68}$ \\
\bottomrule
\end{tabular}

\vspace{0.7em}

\begin{tabular}{lccccccccc}
\toprule
\textbf{Method} & \textbf{I+P+Q+R} & \textbf{I+P+Q+S} & \textbf{I+P+R+S} & \textbf{I+Q+R+S} & \textbf{P+Q+R+S} & \textbf{C+I+P+Q+R} & \textbf{C+I+P+Q+S} & \textbf{C+I+P+R+S} & \textbf{C+I+Q+R+S} \\
\midrule
SRC-C & $33.64$ & $18.29$ & $23.99$ & $16.28$ & $27.32$ & $27.30$ & $29.33$ & $28.16$ & $37.40$ \\
SRC-I & $28.50$ & $18.03$ & $24.77$ & $24.94$ & $22.50$ & $24.77$ & $20.76$ & $27.31$ & $24.03$ \\
SRC-P & $39.32$ & $32.39$ & $29.68$ & $21.66$ & $40.28$ & $31.17$ & $28.74$ & $34.43$ & $31.30$ \\
SRC-Q & $9.68$ & $27.00$ & $2.86$ & $29.82$ & $17.20$ & $26.75$ & $14.50$ & $2.46$ & $18.09$ \\
SRC-R & $59.14$ & $18.10$ & $30.68$ & $24.93$ & $40.55$ & $38.13$ & $23.98$ & $30.68$ & $37.52$ \\
SRC-S & $34.32$ & $28.36$ & $36.59$ & $23.80$ & $41.95$ & $29.38$ & $38.99$ & $31.27$ & $34.29$ \\
\midrule
Any-Expert Acc. & $79.43$ & $71.97$ & $65.65$ & $71.09$ & $81.22$ & $78.45$ & $70.83$ & $67.02$ & $78.70$ \\
ORACLE & $68.99$ & $58.83$ & $54.00$ & $63.14$ & $68.10$ & $68.84$ & $57.31$ & $52.94$ & $66.53$ \\
\midrule
UNIFORM & $65.56$ & $58.96$ & $50.07$ & $57.77$ & $66.43$ & $65.75$ & $54.39$ & $53.21$ & $62.41$ \\
DC & $60.39{\pm}2.53$ & $58.37{\pm}0.73$ & $50.24{\pm}2.94$ & $56.34{\pm}1.27$ & $67.19{\pm}2.85$ & $64.66{\pm}3.52$ & $55.76{\pm}3.00$ & $54.34{\pm}2.97$ & $63.90{\pm}2.23$ \\
\midrule
XI-FORM & $\mathbf{71.33}$ & $\mathbf{61.54}$ & $\mathbf{55.09}$ & $\mathbf{63.75}$ & $\mathbf{70.92}$ & $68.69$ & $58.33$ & $54.60$ & $\mathbf{68.29}$ \\
XI-FORM-A & $68.80$ & $61.25$ & $54.83$ & $63.26$ & $69.50$ & $68.68$ & $57.39$ & $\mathbf{55.67}$ & $67.36$ \\
XI-FORM-B & $70.91$ & $61.22$ & $54.81$ & $63.38$ & $70.15$ & $\mathbf{68.71}$ & $\mathbf{59.23}$ & $53.62$ & $67.54$ \\
\bottomrule
\end{tabular}

\vspace{0.7em}

\begin{tabular}{lcccc}
\toprule
\textbf{Method} & \textbf{C+P+Q+R+S} & \textbf{I+P+Q+R+S} & \textbf{C+I+P+Q+R+S} & \textbf{Mean} \\
\midrule
SRC-C & $40.58$ & $24.10$ & $23.13$ & $30.85$ \\
SRC-I & $22.67$ & $19.42$ & $21.64$ & $22.84$ \\
SRC-P & $39.73$ & $46.40$ & $32.25$ & $34.01$ \\
SRC-Q & $11.40$ & $16.69$ & $18.81$ & $15.28$ \\
SRC-R & $44.80$ & $34.46$ & $23.63$ & $36.40$ \\
SRC-S & $44.38$ & $32.50$ & $32.39$ & $32.66$ \\
\midrule
Any-Expert Acc. & $82.75$ & $77.49$ & $72.06$ & $74.67$ \\
ORACLE & $68.76$ & $63.25$ & $58.01$ & $63.51$ \\
\midrule
UNIFORM & $65.73$ & $65.41$ & $58.21$ & $59.91$ \\
DC & $67.10{\pm}2.60$ & $65.75{\pm}1.04$ & $56.22{\pm}2.76$ & $59.83$ \\
\midrule
XI-FORM & $\mathbf{69.51}$ & $\mathbf{67.36}$ & $61.32$ & $\mathbf{64.91}$ \\
XI-FORM-A & $68.98$ & $67.33$ & $60.28$ & $64.14$ \\
XI-FORM-B & $69.03$ & $67.33$ & $\mathbf{63.50}$ & $64.29$ \\
\bottomrule
\end{tabular}

\caption{DomainNet classification accuracy under the \textbf{Non-Uniform} target-mixture strategy (all-source setting, 0-1-loss constraints). Abbreviations: C=clipart, I=infograph, P=painting, Q=quickdraw, R=real, S=sketch. For the 6-domain target the SIX\_LOW\_clipart\_real weight configuration is used. Part~III.}
\label{tab:domainnet_non_uniform_part3}

\end{table*}
\begin{table*}[t]
\centering
\small
\setlength{\tabcolsep}{1.5pt}
\begin{tabular}{lccccccccc}
\toprule
\textbf{Method} & \textbf{C+I} & \textbf{C+P} & \textbf{C+Q} & \textbf{C+R} & \textbf{C+S} & \textbf{I+P} & \textbf{I+Q} & \textbf{I+R} & \textbf{I+S} \\
\midrule
SRC-C & $44.23$ & $51.98$ & $41.72$ & $57.18$ & $54.14$ & $19.45$ & $9.19$ & $24.65$ & $21.61$ \\
SRC-I & $27.53$ & $17.96$ & $11.04$ & $26.33$ & $17.11$ & $27.27$ & $20.35$ & $35.64$ & $26.42$ \\
SRC-P & $24.47$ & $50.75$ & $20.55$ & $39.05$ & $33.80$ & $39.16$ & $8.96$ & $27.46$ & $22.21$ \\
SRC-Q & $4.21$ & $4.78$ & $38.30$ & $5.33$ & $6.34$ & $1.29$ & $34.81$ & $1.84$ & $2.85$ \\
SRC-R & $33.69$ & $44.06$ & $25.38$ & $64.57$ & $40.49$ & $27.83$ & $9.15$ & $48.34$ & $24.26$ \\
SRC-S & $23.45$ & $31.73$ & $25.00$ & $40.09$ & $53.45$ & $16.58$ & $9.85$ & $24.94$ & $38.30$ \\
\midrule
Any-Expert Acc. & $65.73$ & $80.11$ & $78.67$ & $85.53$ & $81.39$ & $60.52$ & $59.08$ & $65.94$ & $61.80$ \\
ORACLE & $56.16$ & $64.44$ & $68.36$ & $76.80$ & $71.20$ & $48.51$ & $52.74$ & $57.81$ & $51.97$ \\
\midrule
UNIFORM & $49.78$ & $66.08$ & $62.42$ & $68.48$ & $61.05$ & $49.38$ & $45.72$ & $51.78$ & $44.35$ \\
DC & $51.66{\pm}0.53$ & $67.99{\pm}1.64$ & $58.75{\pm}8.81$ & $62.06{\pm}1.68$ & $64.48{\pm}2.04$ & $49.23{\pm}1.41$ & $45.51{\pm}1.24$ & $48.80{\pm}2.85$ & $44.04{\pm}1.77$ \\
\midrule
XI-FORM & $\mathbf{56.55}$ & $\mathbf{68.26}$ & $\mathbf{70.30}$ & $\mathbf{76.35}$ & $\mathbf{70.99}$ & $\mathbf{50.74}$ & $\mathbf{52.88}$ & $\mathbf{57.19}$ & $\mathbf{52.02}$ \\
XI-FORM-A & $56.43$ & $66.90$ & $68.06$ & $76.01$ & $70.12$ & $50.55$ & $52.00$ & $55.87$ & $51.83$ \\
XI-FORM-B & $56.39$ & $65.84$ & $68.24$ & $75.55$ & $69.22$ & $49.74$ & $52.38$ & $56.30$ & $51.93$ \\
\bottomrule
\end{tabular}

\vspace{0.7em}

\begin{tabular}{lccccccccc}
\toprule
\textbf{Method} & \textbf{P+Q} & \textbf{P+R} & \textbf{P+S} & \textbf{Q+R} & \textbf{Q+S} & \textbf{R+S} & \textbf{C+I+P} & \textbf{C+I+Q} & \textbf{C+I+R} \\
\midrule
SRC-C & $16.94$ & $32.40$ & $29.36$ & $22.14$ & $19.10$ & $34.56$ & $37.69$ & $31.77$ & $41.31$ \\
SRC-I & $10.78$ & $26.07$ & $16.85$ & $19.15$ & $9.93$ & $25.22$ & $24.66$ & $20.50$ & $31.47$ \\
SRC-P & $35.24$ & $53.74$ & $48.49$ & $23.54$ & $18.29$ & $36.79$ & $38.21$ & $19.02$ & $33.41$ \\
SRC-Q & $35.38$ & $2.41$ & $3.42$ & $35.93$ & $36.94$ & $3.97$ & $3.35$ & $27.11$ & $3.28$ \\
SRC-R & $19.52$ & $58.71$ & $34.63$ & $40.03$ & $15.95$ & $55.14$ & $33.20$ & $22.30$ & $50.20$ \\
SRC-S & $18.13$ & $33.22$ & $46.58$ & $26.49$ & $39.85$ & $54.94$ & $24.52$ & $20.07$ & $29.14$ \\
\midrule
Any-Expert Acc. & $73.46$ & $80.32$ & $76.18$ & $78.88$ & $74.74$ & $81.60$ & $68.53$ & $69.67$ & $74.38$ \\
ORACLE & $64.91$ & $67.81$ & $59.70$ & $72.58$ & $66.65$ & $71.79$ & $53.30$ & $59.12$ & $64.79$ \\
\midrule
UNIFORM & $62.02$ & $68.08$ & $60.65$ & $64.42$ & $56.99$ & $63.05$ & $54.71$ & $54.66$ & $58.87$ \\
DC & $58.32{\pm}7.50$ & $58.88{\pm}0.68$ & $63.59{\pm}1.64$ & $57.11{\pm}1.51$ & $49.71{\pm}6.61$ & $60.14{\pm}5.10$ & $56.37{\pm}0.68$ & $52.52{\pm}6.47$ & $60.46{\pm}4.14$ \\
\midrule
XI-FORM & $\mathbf{65.45}$ & $\mathbf{70.30}$ & $\mathbf{64.01}$ & $\mathbf{72.56}$ & $\mathbf{66.98}$ & $\mathbf{72.17}$ & $\mathbf{58.06}$ & $\mathbf{60.26}$ & $64.94$ \\
XI-FORM-A & $65.45$ & $69.10$ & $61.63$ & $71.87$ & $66.08$ & $71.56$ & $56.18$ & $59.76$ & $\mathbf{65.03}$ \\
XI-FORM-B & $65.45$ & $69.61$ & $60.58$ & $71.94$ & $66.69$ & $70.97$ & $55.81$ & $59.92$ & $64.79$ \\
\bottomrule
\end{tabular}

\caption{DomainNet classification accuracy under the \textbf{Uniform} target-mixture strategy (all-source setting, 0-1-loss constraints). Abbreviations: C=clipart, I=infograph, P=painting, Q=quickdraw, R=real, S=sketch. For the 6-domain target the SIX\_UNIFORM\_TRUE weight configuration is used. Part~I.}
\label{tab:domainnet_uniform_part1}

\end{table*}

\begin{table*}[t]
\centering
\small
\setlength{\tabcolsep}{1.5pt}
\begin{tabular}{lccccccccc}
\toprule
\textbf{Method} & \textbf{C+I+S} & \textbf{C+P+Q} & \textbf{C+P+R} & \textbf{C+P+S} & \textbf{C+Q+R} & \textbf{C+Q+S} & \textbf{C+R+S} & \textbf{I+P+Q} & \textbf{I+P+R} \\
\midrule
SRC-C & $39.64$ & $36.86$ & $46.40$ & $44.73$ & $40.48$ & $38.81$ & $48.35$ & $15.48$ & $25.02$ \\
SRC-I & $25.16$ & $13.77$ & $24.74$ & $18.43$ & $20.58$ & $14.27$ & $25.24$ & $20.84$ & $31.81$ \\
SRC-P & $27.70$ & $35.63$ & $50.03$ & $44.31$ & $30.83$ & $25.12$ & $39.51$ & $28.40$ & $42.79$ \\
SRC-Q & $4.61$ & $27.55$ & $3.72$ & $5.05$ & $27.48$ & $28.81$ & $4.98$ & $25.45$ & $1.62$ \\
SRC-R & $32.66$ & $27.20$ & $55.10$ & $37.56$ & $44.19$ & $26.66$ & $54.56$ & $17.32$ & $45.21$ \\
SRC-S & $38.31$ & $26.58$ & $35.65$ & $44.82$ & $31.20$ & $40.37$ & $49.44$ & $17.78$ & $26.85$ \\
\midrule
Any-Expert Acc. & $70.29$ & $78.28$ & $82.99$ & $78.90$ & $84.13$ & $80.04$ & $84.75$ & $65.98$ & $70.69$ \\
ORACLE & $59.73$ & $63.51$ & $68.58$ & $60.62$ & $73.92$ & $69.46$ & $74.37$ & $55.79$ & $58.47$ \\
\midrule
UNIFORM & $52.27$ & $64.44$ & $68.65$ & $62.05$ & $68.60$ & $62.00$ & $66.21$ & $54.50$ & $58.71$ \\
DC & $56.85{\pm}1.77$ & $\mathbf{66.04{\pm}1.67}$ & $66.15{\pm}2.75$ & $\mathbf{65.88{\pm}1.80}$ & $65.04{\pm}6.40$ & $64.62{\pm}4.44$ & $68.65{\pm}2.43$ & $50.38{\pm}4.51$ & $58.98{\pm}0.79$ \\
\midrule
XI-FORM & $59.48$ & $64.80$ & $\mathbf{71.53}$ & $65.86$ & $72.99$ & $68.71$ & $72.14$ & $\mathbf{57.34}$ & $\mathbf{60.42}$ \\
XI-FORM-A & $\mathbf{59.97}$ & $65.45$ & $70.95$ & $64.14$ & $\mathbf{73.88}$ & $69.19$ & $\mathbf{73.88}$ & $56.96$ & $60.13$ \\
XI-FORM-B & $59.63$ & $62.92$ & $71.24$ & $63.39$ & $73.23$ & $\mathbf{69.87}$ & $73.56$ & $56.86$ & $60.02$ \\
\bottomrule
\end{tabular}

\vspace{0.7em}

\begin{tabular}{lccccccccc}
\toprule
\textbf{Method} & \textbf{I+P+S} & \textbf{I+Q+R} & \textbf{I+Q+S} & \textbf{I+R+S} & \textbf{P+Q+R} & \textbf{P+Q+S} & \textbf{P+R+S} & \textbf{Q+R+S} & \textbf{C+I+P+Q} \\
\midrule
SRC-C & $23.35$ & $19.10$ & $17.43$ & $26.97$ & $24.19$ & $22.52$ & $32.06$ & $26.14$ & $29.53$ \\
SRC-I & $25.50$ & $27.65$ & $21.34$ & $32.31$ & $20.92$ & $14.61$ & $25.58$ & $21.42$ & $20.20$ \\
SRC-P & $37.08$ & $23.60$ & $17.89$ & $32.28$ & $40.21$ & $34.50$ & $48.89$ & $29.70$ & $31.15$ \\
SRC-Q & $2.95$ & $25.38$ & $26.71$ & $2.88$ & $25.82$ & $27.15$ & $3.32$ & $27.08$ & $21.06$ \\
SRC-R & $27.68$ & $34.31$ & $16.78$ & $44.67$ & $39.21$ & $21.68$ & $49.57$ & $38.67$ & $23.37$ \\
SRC-S & $36.02$ & $22.40$ & $31.57$ & $40.64$ & $28.91$ & $38.08$ & $47.15$ & $42.70$ & $23.37$ \\
\midrule
Any-Expert Acc. & $66.60$ & $71.83$ & $67.74$ & $72.45$ & $80.44$ & $76.35$ & $81.06$ & $82.20$ & $70.77$ \\
ORACLE & $50.90$ & $64.27$ & $59.22$ & $62.66$ & $69.77$ & $62.51$ & $65.60$ & $73.24$ & $56.55$ \\
\midrule
UNIFORM & $52.11$ & $58.66$ & $52.06$ & $56.27$ & $68.44$ & $61.84$ & $66.05$ & $66.00$ & $57.50$ \\
DC & $52.05{\pm}3.59$ & $58.85{\pm}2.14$ & $48.81{\pm}4.42$ & $59.67{\pm}3.86$ & $64.90{\pm}4.77$ & $61.56{\pm}4.82$ & $66.55{\pm}2.84$ & $64.32{\pm}4.19$ & $55.71{\pm}4.87$ \\
\midrule
XI-FORM & $\mathbf{54.74}$ & $\mathbf{64.83}$ & $59.64$ & $\mathbf{62.71}$ & $\mathbf{71.72}$ & $\mathbf{65.02}$ & $\mathbf{70.16}$ & $72.84$ & $58.15$ \\
XI-FORM-A & $53.23$ & $63.74$ & $59.66$ & $62.22$ & $70.89$ & $63.85$ & $67.71$ & $\mathbf{72.91}$ & $\mathbf{58.70}$ \\
XI-FORM-B & $52.86$ & $63.93$ & $\mathbf{59.79}$ & $62.51$ & $70.89$ & $62.91$ & $68.32$ & $72.42$ & $58.00$ \\
\bottomrule
\end{tabular}

\caption{DomainNet classification accuracy under the \textbf{Uniform} target-mixture strategy (all-source setting, 0-1-loss constraints). Abbreviations: C=clipart, I=infograph, P=painting, Q=quickdraw, R=real, S=sketch. For the 6-domain target the SIX\_UNIFORM\_TRUE weight configuration is used. Part~II.}
\label{tab:domainnet_uniform_part2}

\end{table*}
\begin{table*}[t]
\centering
\small
\setlength{\tabcolsep}{1.5pt}
\begin{tabular}{lccccccccc}
\toprule
\textbf{Method} & \textbf{C+I+P+R} & \textbf{C+I+P+S} & \textbf{C+I+Q+R} & \textbf{C+I+Q+S} & \textbf{C+I+R+S} & \textbf{C+P+Q+R} & \textbf{C+P+Q+S} & \textbf{C+P+R+S} & \textbf{C+Q+R+S} \\
\midrule
SRC-C & $37.00$ & $36.32$ & $32.35$ & $31.67$ & $39.14$ & $35.92$ & $35.24$ & $42.71$ & $38.06$ \\
SRC-I & $30.12$ & $24.67$ & $26.54$ & $21.09$ & $31.01$ & $21.52$ & $16.07$ & $25.99$ & $22.41$ \\
SRC-P & $42.96$ & $38.22$ & $28.52$ & $23.78$ & $35.59$ & $40.97$ & $36.23$ & $48.04$ & $33.60$ \\
SRC-Q & $3.10$ & $3.92$ & $21.13$ & $21.95$ & $3.99$ & $21.34$ & $22.16$ & $4.20$ & $22.23$ \\
SRC-R & $44.80$ & $31.33$ & $37.22$ & $23.75$ & $45.18$ & $40.52$ & $27.05$ & $48.48$ & $40.90$ \\
SRC-S & $29.52$ & $38.15$ & $25.80$ & $34.43$ & $40.58$ & $30.25$ & $38.88$ & $45.03$ & $41.31$ \\
\midrule
Any-Expert Acc. & $74.73$ & $71.96$ & $75.52$ & $72.75$ & $76.71$ & $81.96$ & $79.19$ & $83.15$ & $83.94$ \\
ORACLE & $60.87$ & $55.03$ & $65.00$ & $62.15$ & $66.16$ & $68.34$ & $62.76$ & $67.20$ & $73.28$ \\
\midrule
UNIFORM & $61.10$ & $56.27$ & $60.96$ & $56.13$ & $59.73$ & $68.50$ & $63.67$ & $67.27$ & $67.13$ \\
DC & $60.56{\pm}3.67$ & $\mathbf{59.75{\pm}1.18}$ & $61.38{\pm}1.92$ & $55.99{\pm}4.72$ & $63.71{\pm}2.71$ & $69.00{\pm}1.86$ & $\mathbf{67.58{\pm}1.63}$ & $69.23{\pm}1.92$ & $69.52{\pm}2.11$ \\
\midrule
XI-FORM & $63.52$ & $58.35$ & $64.20$ & $62.92$ & $65.05$ & $\mathbf{69.97}$ & $64.28$ & $\mathbf{69.90}$ & $70.70$ \\
XI-FORM-A & $\mathbf{63.72}$ & $58.41$ & $\mathbf{64.94}$ & $62.82$ & $\mathbf{65.77}$ & $69.58$ & $64.66$ & $69.88$ & $\mathbf{70.74}$ \\
XI-FORM-B & $63.52$ & $57.94$ & $64.45$ & $\mathbf{63.26}$ & $65.76$ & $68.19$ & $62.97$ & $69.06$ & $70.53$ \\
\bottomrule
\end{tabular}

\vspace{0.7em}

\begin{tabular}{lccccccccc}
\toprule
\textbf{Method} & \textbf{I+P+Q+R} & \textbf{I+P+Q+S} & \textbf{I+P+R+S} & \textbf{I+Q+R+S} & \textbf{P+Q+R+S} & \textbf{C+I+P+Q+R} & \textbf{C+I+P+Q+S} & \textbf{C+I+P+R+S} & \textbf{C+I+Q+R+S} \\
\midrule
SRC-C & $19.84$ & $19.16$ & $26.63$ & $21.98$ & $25.55$ & $31.25$ & $30.31$ & $35.95$ & $32.55$ \\
SRC-I & $26.74$ & $21.29$ & $31.21$ & $27.63$ & $22.61$ & $25.26$ & $20.99$ & $29.55$ & $25.75$ \\
SRC-P & $35.48$ & $30.74$ & $42.55$ & $28.11$ & $40.56$ & $36.39$ & $32.37$ & $41.74$ & $30.29$ \\
SRC-Q & $19.65$ & $20.47$ & $2.51$ & $20.54$ & $20.75$ & $16.96$ & $17.51$ & $3.38$ & $17.54$ \\
SRC-R & $33.41$ & $19.94$ & $41.37$ & $33.79$ & $37.09$ & $35.21$ & $23.86$ & $40.98$ & $35.21$ \\
SRC-S & $23.02$ & $31.65$ & $37.80$ & $34.08$ & $38.53$ & $27.45$ & $34.33$ & $39.41$ & $37.20$ \\
\midrule
Any-Expert Acc. & $72.82$ & $70.05$ & $74.01$ & $74.80$ & $81.24$ & $74.88$ & $72.82$ & $76.29$ & $76.74$ \\
ORACLE & $62.24$ & $56.45$ & $59.60$ & $65.67$ & $67.92$ & $61.58$ & $56.91$ & $61.29$ & $65.74$ \\
\midrule
UNIFORM & $61.06$ & $56.23$ & $59.83$ & $59.69$ & $67.23$ & $61.83$ & $57.66$ & $61.29$ & $60.63$ \\
DC & $57.67{\pm}3.07$ & $53.93{\pm}4.72$ & $59.27{\pm}3.78$ & $57.19{\pm}8.02$ & $67.95{\pm}2.44$ & $60.55{\pm}2.84$ & $57.70{\pm}3.61$ & $63.72{\pm}2.09$ & $59.09{\pm}5.09$ \\
\midrule
XI-FORM & $\mathbf{63.94}$ & $\mathbf{60.64}$ & $\mathbf{63.89}$ & $\mathbf{66.27}$ & $\mathbf{70.94}$ & $\mathbf{63.65}$ & $59.47$ & $\mathbf{63.97}$ & $\mathbf{66.23}$ \\
XI-FORM-A & $63.14$ & $58.54$ & $61.85$ & $66.00$ & $69.28$ & $63.65$ & $\mathbf{59.82}$ & $63.66$ & $65.64$ \\
XI-FORM-B & $63.09$ & $58.50$ & $62.25$ & $66.12$ & $69.49$ & $63.55$ & $59.34$ & $63.17$ & $65.44$ \\
\bottomrule
\end{tabular}

\vspace{0.7em}

\begin{tabular}{lcccc}
\toprule
\textbf{Method} & \textbf{C+P+Q+R+S} & \textbf{I+P+Q+R+S} & \textbf{C+I+P+Q+R+S} & \textbf{Mean} \\
\midrule
SRC-C & $35.31$ & $22.53$ & $31.10$ & $31.70$ \\
SRC-I & $21.85$ & $25.85$ & $23.91$ & $23.17$ \\
SRC-P & $40.48$ & $36.13$ & $36.55$ & $34.25$ \\
SRC-Q & $17.83$ & $16.58$ & $14.78$ & $15.01$ \\
SRC-R & $37.59$ & $32.20$ & $33.36$ & $35.56$ \\
SRC-S & $39.66$ & $33.20$ & $36.18$ & $33.59$ \\
\midrule
Any-Expert Acc. & $81.77$ & $74.50$ & $76.00$ & $75.23$ \\
ORACLE & $66.68$ & $61.53$ & $61.84$ & $63.26$ \\
\midrule
UNIFORM & $66.78$ & $60.91$ & $61.84$ & $60.26$ \\
DC & $68.47{\pm}2.55$ & $59.04{\pm}2.45$ & $62.19{\pm}1.56$ & $59.79$ \\
\midrule
XI-FORM & $68.57$ & $\mathbf{65.14}$ & $64.10$ & $\mathbf{64.72}$ \\
XI-FORM-A & $\mathbf{68.90}$ & $64.02$ & $\mathbf{64.24}$ & $64.23$ \\
XI-FORM-B & $68.05$ & $64.19$ & $63.38$ & $63.96$ \\
\bottomrule
\end{tabular}

\caption{DomainNet classification accuracy under the \textbf{Uniform} target-mixture strategy (all-source setting, 0-1-loss constraints). Abbreviations: C=clipart, I=infograph, P=painting, Q=quickdraw, R=real, S=sketch. For the 6-domain target the SIX\_UNIFORM\_TRUE weight configuration is used. Part~III.}
\label{tab:domainnet_uniform_part3}

\end{table*}

\end{document}